\documentclass{article}

\usepackage{microtype}
\usepackage{graphicx}
\usepackage{subcaption}
\usepackage{booktabs} 

\usepackage{color-edits}
\usepackage{amssymb,threeparttable}
\addauthor{xw}{brown}
\usepackage{hyperref}

\newcommand{\theHalgorithm}{\arabic{algorithm}}

\usepackage[preprint]{icml2027}

\usepackage{amsmath}
\usepackage{mathtools}
\usepackage{amsthm}
\usepackage{bm}
\usepackage{stfloats}
\usepackage{array}
\usepackage{multirow}
\usepackage{makecell}
\usepackage{colortbl}
\usepackage{bbm}
\usepackage{txfonts}

\makeatletter
\renewcommand{\theHALC@line}{\theHalgorithm.\arabic{ALC@line}}
\newcommand{\linelabel}[1]{%
  \addtocounter{ALC@line}{-1}%
  \refstepcounter{ALC@line}%
  \label{#1}%
}
\makeatother

\usepackage[capitalize,noabbrev]{cleveref}

\theoremstyle{plain}

\theoremstyle{definition}

\theoremstyle{remark}

\newcommand{\sg}{\operatorname{sg}}
\newlength{\origaboverulesep}
\newlength{\origbelowrulesep}
\newcommand{\btop}{\rule{0pt}{\dimexpr\ht\strutbox+\origbelowrulesep\relax}}
\newcommand{\bbot}{\rule[\dimexpr-\dp\strutbox-\origaboverulesep\relax]{0pt}{0pt}}

\usepackage[textsize=tiny]{todonotes}

\icmltitlerunning{Physically Aware Post-Training for Diffusion-Based Protein Dynamics}

\begin{document}

\twocolumn[
  \icmltitle{Physically Aware Post-Training for Diffusion-Based Protein Dynamics}



  \icmlsetsymbol{equal}{*}

  \begin{icmlauthorlist}
    \icmlauthor{Haolin Cong}{cmu}
    \icmlauthor{Kevin Han}{cmu}
    \icmlauthor{Xiaoyu Wu}{cmu}
    \icmlauthor{Niloofar Mireshghallah}{cmu}
  \end{icmlauthorlist}

  \icmlaffiliation{cmu}{Carnegie Mellon University}

  \icmlcorrespondingauthor{Haolin Cong}{hcong@andrew.cmu.edu}

  \icmlkeywords{Machine Learning, ICML}

  \vskip 0.3in
]



\printAffiliationsAndNotice{}  

\begin{abstract}
    Molecular dynamics (MD) has been proven to be an effective tool for simulating protein ensembles, kinetics, and state transitions. Inspired by the autoregressive nature of classical MD, autoregressive diffusion models have been proposed to offer significant speedups for simulating microsecond-scale protein dynamics. Unfortunately, they also suffer from error accumulation and structural degradation over time. To address this, we introduce SPARC-MD, a state-of-the-art, all-atom MD diffusion model trained with a novel physically aware post-training method. Our method (1) achieves near state-of-the-art performance on ensemble accuracy with only teacher forcing and MSE loss, (2) mitigates autoregressive error accumulation by simulating inference-style errors with short rollouts, and (3) enforces local geometric constraints by backpropagating a physical loss gradient through the denoising steps of the inference sampler. SPARC-MD achieves state-of-the-art performance on the ATLAS benchmark with substantial improvements in protein flexibility and distributional accuracy while being $1.57\times$ faster than previous methods. Our method also decreases the magnitude of energy fluctuations by 70\% and drift by 67\% compared to baseline methods while increasing the fraction of locally structurally valid states by $2.13\times$. All in all, SPARC-MD efficiently generates protein trajectories that reproduce ensemble characteristics and satisfy local structural constraints, thus taking an important step towards biologically accurate diffusion MD.
\end{abstract}

\section{Introduction}

\begin{figure*}[t]
    \centering
    \includegraphics[width=\linewidth]{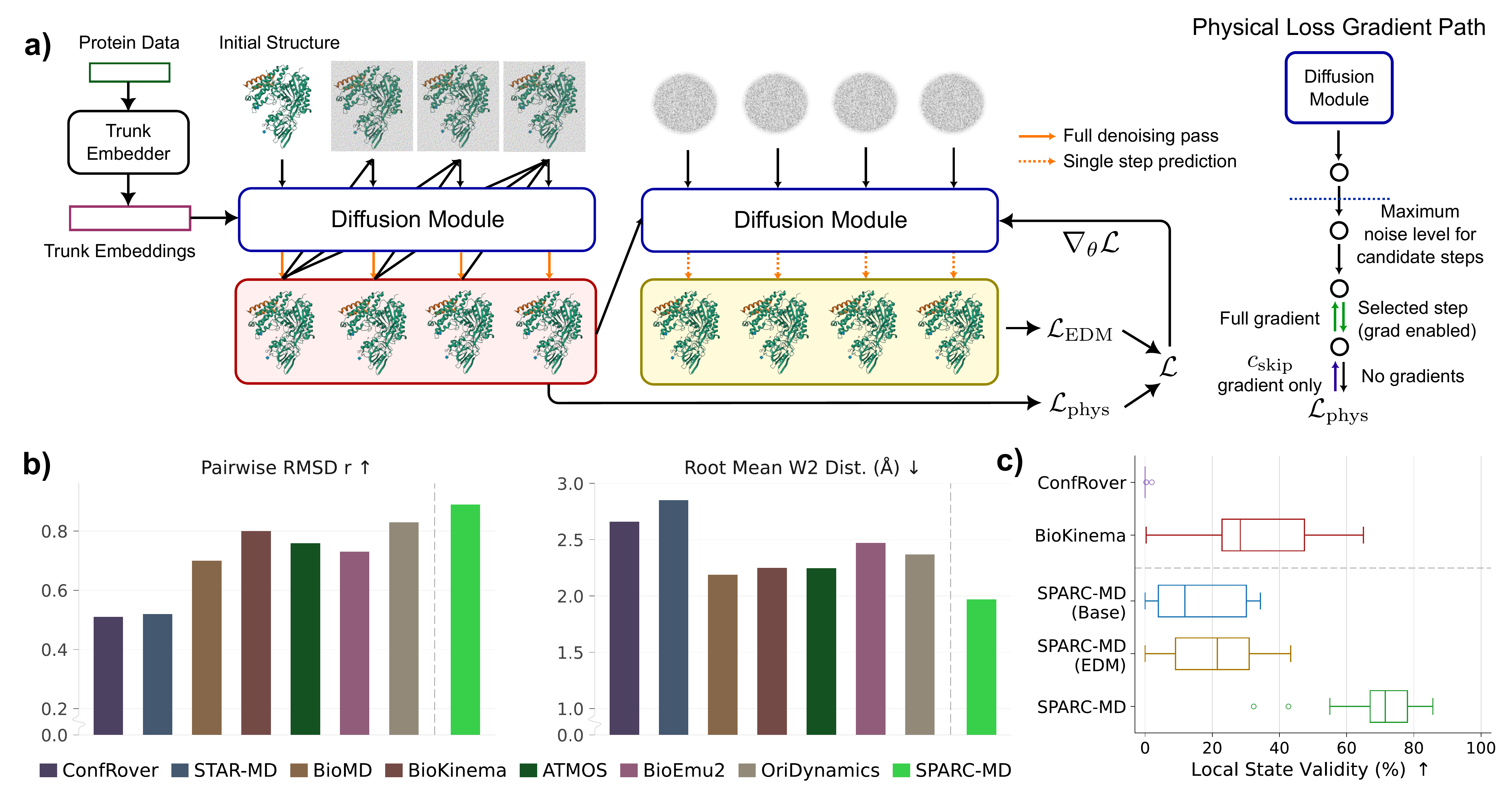}
    \caption{\textbf{SPARC-MD overview.} \textbf{(a)} The model is pretrained using teacher forcing, then post-trained on synthetic context generated with short rollouts. We add physical awareness by applying a physical loss on the rollout itself and backpropagating gradients using unfrozen denoising steps. Protein diagram sourced from \citet{pdb6okd}. \textbf{(b)} SPARC-MD outperforms existing protein MD and ensemble generation methods in protein flexibility fidelity and distributional accuracy. \textbf{(c)} SPARC-MD's physically aware training component markedly improves structural validity.}
    \label{fig:overview}
\end{figure*}

Although static crystal structures are valuable for a basic understanding of a protein, comprehensively capturing protein behavior requires viewing the evolution of a protein over time. Such conformational changes capture motions such as folding and pocket opening \cite{nussinov2023protein, BONOMI2017106}, which are valuable for studying protein motions and applications in drug discovery, gene regulation, and viral entry \cite{boehr2009role, NUSSINOV2026276}. Although ensemble generators can generate the time-independent states a protein can take \cite{boltzmann_noe, bioemu_lewis, gastegger2026bioemu2, alphaflow, lu2025eba, yang2026oridynamics}, molecular dynamics (MD) provides a complete picture of protein motions, including kinetics, transition pathways, and temporal correlations between states.

Currently, protein dynamics are typically simulated using classical MD methods that involve little machine learning. However, classical MD requires integration steps on the scale of femtoseconds, while protein folding and other biological motions often occur at the microsecond to millisecond scale. Therefore, in order to study biological motions of interest, classical MD is too slow to be computationally feasible across long timescales. To address this, diffusion models capable of taking long timesteps have been proposed as a less accurate but significantly faster method for accelerating MD simulation \cite{hsu2024score, jing2024mdgen}.

Following classical MD, a natural generation method for diffusion-based MD is autoregressive generation. However, autoregressive generation tends to produce compounding errors over time \cite{feng2026biomd, shoghi2026scalable}. Different models tackle this problem in different ways: for example, STAR-MD \cite{shoghi2026scalable} utilizes long histories and context corruption to prevent degradation over time. On the other hand, BioMD \cite{feng2026biomd} and BioKinema \cite{feng2026biokinema} use hierarchical generation to simulate longer trajectory blocks at once, greatly reducing the number of autoregressive steps. While such methods encourage robustness in long rollouts, past work has shown that they also have clear limitations. For example, in video generation, training with context corruption leads to a distribution mismatch with context seen at inference time, leading to lower-quality outputs \cite{zhu2026causal}. Hierarchical generation can reduce error accumulation by reducing the number of autoregressive steps, but this does not address the source of the issue, which is that there exists a train-test gap which exposes the model to out-of-distribution context during inference time.

In order to improve the structural plausibility of generated trajectories, previous work in diffusion MD has attempted to apply auxiliary losses alongside the main diffusion loss objective \cite{feng2026biomd, feng2026biokinema}. However, these losses are applied to predictions from arbitrarily noisy samples, which may be ineffective as such scoring methods can only judge the quality of generated output at low noise levels \cite{xu2023imagereward}.

We propose \textbf{S}hort \textbf{P}hysically-\textbf{A}ware \textbf{R}ollout \textbf{C}orrections for \textbf{M}olecular \textbf{D}ynamics (SPARC-MD), an all-atom MD diffusion model trained using a novel autoregressive training method. Our training method consists of a teacher forcing pretraining phase followed by a physically aware post-training phase. This post-training phase reduces autoregressive error accumulation by training on generated rollouts from partially noised frames, ensuring that the model trains on context that resembles those encountered during inference. It also improves energy stability and reduces unphysical artifacts by applying a physical training component focused on enforcing local geometric constraints. This component uses a custom physical loss that is applied directly to the rollouts. We optimize for this loss by backpropagating its gradients into the model via unfrozen denoising steps, ensuring that gradient signs do not flip by enabling gradient flows through skip connections of the EDM sampler.

We find that SPARC-MD trained with physically aware training achieves state-of-the-art performance on the ATLAS dataset and beats SPARC-MD variants trained with only pretraining or non-physical post-training. First, we find that simple teacher forcing with MSE loss is already sufficient for near state-of-the-art performance on ensemble accuracy metrics. Then, we determine that training on self-generated rollouts alone is an effective strategy for reducing autoregressive error accumulation in protein MD and increases local structural validity by 33\%. Adding the SPARC-MD physical training component increases it by another $3.54\times$, resulting in a local state validity rate $\bm{2.13\times}$ that of baselines and \textbf{68\%} higher than when using a standard auxiliary physical loss. In general, our physically aware post-training method decreases energy fluctuation by \textbf{70\%} and drift by \textbf{67\%} compared to baseline methods, suggesting that the explicit physical training component also significantly improves energy stability. Surprisingly, adding SPARC-MD's physical training component leads to overall better ensemble accuracy metrics. Finally, we demonstrate that SPARC-MD achieves these results while incurring $1.57\times$ speedups compared to previous state of the art methods.

\section{Related Work}
\textbf{Generative Protein Dynamics.} Prior work in generative MD models offers various approaches for capturing the evolution of protein conformations over time. EquiJump \cite{costa2024equijump} and TITO \cite{tito} learn the transition distribution to the next state using a large integration step. MDGen \cite{jing2024mdgen} conditions on unmasked frames in the trajectory to generate the entire trajectory simultaneously, thus modeling the entire trajectory as a singular object. ConfRover \cite{shen2025confrover} and STAR-MD \cite{shoghi2026scalable} generate trajectories autoregressively while conditioning on long contexts to account for the partial observability of protein states. Finally, BioMD \cite{feng2026biomd}, BioKinema \cite{feng2026biokinema}, and ATMOS \cite{shi2026atmos} use coarse-to-fine generation to increase trajectory length per output, thus reducing the number of required autoregressive steps. SPARC-MD follows a similar approach to ConfRover and STAR-MD by using autoregressive generation; however, instead of using context corruption to ensure robust rollouts, we train directly on model-generated outputs. This method preserves the causal nature of MD while limiting error accumulation.

\textbf{Diffusion Post-Training.} Autoregressive generation suffers from error accumulation and exposure bias as inference-time context diverges from the training data distribution. While injecting noise into context frames can mitigate autoregressive error accumulation \cite{chen2024diffusionforcing}, it also misaligns the model with respect to the actual context distribution \cite{zhu2026causal}. Post-training approaches that address this problem include distilling a student autoregressive model from a teacher model by generating student rollouts and scoring using the distribution matching distillation (DMD) loss \cite{huang2025self, liu2026rolling, zhu2026causal}. However, in cases like ours where a teacher model is not available, resampling forcing, where an autoregressive model performs rollouts from partial noise, can be a useful method for simulating inference-time errors \cite{guo2026endtoendtrainingautoregressivevideo}. Direct finetuning can also be effective at guiding the model towards desired characteristics that can be expressed as differentiable rewards. Methods include scoring one-step outputs at a random inference step \cite{xu2023imagereward} or scoring clean outputs and backpropagating the reward gradient through denoising steps \cite{clark2024draft, wu2024drtune}. Past work in protein ensemble generators also include direct preference optimization \cite{rafailov2023direct} to finetune on physical rewards, such as desired energy profiles \cite{lu2025eba}. SPARC-MD addresses prevailing problems in autoregressive diffusion MD, such as error accumulation, exposure bias, and prevalence of unphysical artifacts, using our novel physics-aware post-training component inspired by similar methods in image and video generation.

\section{Methods}
SPARC-MD's post-training method uses two components. First, we generate synthetic context by performing a short rollout from partially noised frames. This is followed by regular teacher forcing using the synthetic context. Second, we apply a physical loss to the synthetic context and backpropagate its gradient into the model via unfrozen denoising steps. The full algorithm can be found in Algorithm \ref{alg:phys}.

\subsection{Two-Stage Autoregressive Training}
\label{sec:autoreg}
We model molecular dynamics causally where, given current time $T$, history length $h$, and block length $k$, future frames $\boldsymbol{x}_0^{T+1:T+k}$ depend on context frames $\boldsymbol{x}_H = \boldsymbol{x}_0^{T-h+1:T}$. Thus, we learn the distribution $p(\boldsymbol{x}_0^{T+1:T+k} \mid \boldsymbol{x}_0^{T-h+1:T}, \boldsymbol{e}, \boldsymbol{f}, \tau)$ where $\boldsymbol{e}$ represents the system-specific trunk embeddings, $\boldsymbol{f}$ is the input atom and token feature dictionary, and $\tau$ is the timestep in ns. We train the model using the EDM framework \cite{karras2022edm} in two phases. To increase throughput, we choose to use block-wise autoregressive generation and generate a block of $k$ frames at a time.

\textbf{Teacher Forcing Pretraining.} Given a set of clean context frames $\boldsymbol{x}_H$, we noise the future frames $\boldsymbol{x}_0$ and aim to predict the clean frames from that noise level. Each $\sigma$ is sampled i.i.d. where $\ln(\sigma / \sigma_\text{data}) \sim N(p_\text{mean}, p_\text{std}^2)$. This creates noisy frames $\boldsymbol{x}_\sigma = \boldsymbol{x}_0 + \sigma\varepsilon$ where $\varepsilon \sim N(0, I)$. We train the model with the EDM loss function
\begin{equation}
\resizebox{0.9\linewidth}{!}{
    $\mathcal{L}_\text{EDM} = \mathbb{E}_{\boldsymbol{x}_0, \boldsymbol{x}_\sigma, \sigma}\left[\frac{1}{3c_\text{out}(\sigma)^2}\|D_\theta(\boldsymbol{x}_\sigma, \boldsymbol{x}_H, \sigma) - \boldsymbol{x}_0\|_2^2\right]$
}
\end{equation}
where $D_\theta(\boldsymbol{x}_\sigma, \boldsymbol{x}_H, \sigma)$ is the model's prediction of clean output frames. Following \citet{karras2022edm}, we add a noise-dependent scaling factor $c_\text{out}(\sigma) = (\sigma \cdot \sigma_\text{data})\left(\sigma^2 + \sigma_\text{data}^2\right)^{-\frac{1}{2}}$.

To accelerate training, we perform parallel training by interleaving context and noisy frames and construct a block-wise causal mask such that for all noisy frames, only frames in the same block and context frames in previous blocks are not masked out.

\textbf{Autoregressive Post-Training.} Teacher forcing is susceptible to error accumulation over time. Due to these errors, the context received by the model will gradually drift from the ground truth manifold, further decreasing model performance. Therefore, it is necessary to make the model robust to such accumulating errors. We use a method inspired by \citet{guo2026endtoendtrainingautoregressivevideo} that regenerates frames from partial noise to create moderate amounts of inference-style errors.

First, each frame in the ground truth trajectory is noised to $\sigma_0 \sim U(\sigma_\text{lo}, \sigma_\text{hi})$. This creates a partially noised segment $\boldsymbol{x}_\sigma = \boldsymbol{x}_0 + \sigma_0\varepsilon$. Then, given the clean starting frame, the model autoregressively denoises the remainder of the segment from that sampled noise level using a reduced number of steps $N_\text{context}$, creating synthetic context $\boldsymbol{\hat{x}}_H$. Finally, we train using teacher forcing with those frames as context. We use the standard EDM loss function.

\subsection{Physically Aware Post-Training}

\begin{algorithm}[!t]
\caption{SPARC-MD}
\label{alg:phys}
\begin{algorithmic}[1]
\REQUIRE denoiser $D_\theta$, trajectory $\boldsymbol{x}_0$, starting noise range $(\sigma_\text{lo}, \sigma_\text{hi})$, number of denoising steps $N_\text{context}$, number of gradient steps $N_\text{grad}$, EDM hyperparameters $\gamma_0$, $\eta$, $\lambda$
\STATE $\boldsymbol{\hat{x}}_H \gets \boldsymbol{x}_0^{0}$
\STATE $\sigma_0 \sim U(\sigma_\text{lo}, \sigma_\text{hi})$
\STATE Generate rest of denoising schedule $\sigma_1, \sigma_2, \dots, \sigma_{N_\text{context}}$
\STATE \ $\hat{\sigma}_i \gets \sigma_i(1 + \gamma_0\mathbbm{1}[\sigma_{i+1} > 1])$ \ for $i = 0, \dots, N_\text{context} - 1$
\STATE Select unfrozen denoising steps $\mathcal{G}$ where $|\mathcal{G}| = N_\text{grad}$ and each $\sigma_i < 1$ 
\FOR{block $j \in 0, 1, \dots, \lfloor h / k \rfloor - 1$}
  \STATE $\boldsymbol{x} \gets \boldsymbol{x}_0^{jk+1:(j+1)k} + \sigma_0\varepsilon$, \ $\varepsilon \sim N(0, I)$
  \FOR{$i = 0, \dots, N_\text{context} - 1$}
    \STATE $\boldsymbol{x} \gets \boldsymbol{x} + \lambda\sqrt{\hat{\sigma}_i^2 - \sigma_i^2}\,\varepsilon$, \ $\varepsilon \sim N(0, I)$
    \IF{$i \in \mathcal{G}$}
      \STATE $\boldsymbol{x}_\text{out} \gets D_\theta(\sg(\boldsymbol{x}), \boldsymbol{\hat{x}}_H, \hat{\sigma}_i)$
    \ELSE
      \STATE $\boldsymbol{x}_\text{out} \gets \sg(D_\theta(\boldsymbol{x}, \boldsymbol{\hat{x}}_H, \hat{\sigma}_i))$
    \ENDIF
    \STATE $c_\text{skip}(\hat{\sigma}_i) \gets \sigma_\text{data}^2 / \left(\hat{\sigma}_i^2 + \sigma_\text{data}^2\right)$
    \STATE $\boldsymbol{x}_\text{out} \gets \boldsymbol{x}_\text{out} + c_\text{skip}(\hat{\sigma}_i)(\boldsymbol{x} - \sg(\boldsymbol{x}))$ \linelabel{line:skip}
    \STATE $\boldsymbol{x} \gets \boldsymbol{x} + \eta(\sigma_{i+1}-\hat{\sigma}_i)(\boldsymbol{x} -\boldsymbol{x}_\text{out}) / \hat{\sigma}_i$
  \ENDFOR
  \STATE $\boldsymbol{\hat{x}}^{jk+1:(j+1)k} \gets \boldsymbol{x}$; \ $\boldsymbol{\hat{x}}_H \gets \boldsymbol{\hat{x}}_H \cup \sg(\boldsymbol{\hat{x}}^{jk+1:(j+1)k})$
\ENDFOR
\STATE $\mathcal{L}_\text{phys} \gets \alpha_\text{clash}\mathcal{L}_\text{clash}(\boldsymbol{\hat{x}}) + \alpha_\text{pair}\mathcal{L}_\text{pair}(\boldsymbol{\hat{x}})$
\STATE $\boldsymbol{x}_\sigma \gets \boldsymbol{x}_0 + \sigma\varepsilon$, \ $\ln(\sigma / \sigma_\text{data})\sim N(p_\text{mean}, p_\text{std}^2)$
\STATE $\mathcal{L}_\text{EDM} \gets 1/(3c_\text{out}(\sigma)^2)\|D_\theta(\boldsymbol{x}_\sigma, \boldsymbol{\hat{x}}_H, \sigma) - \boldsymbol{x}_0\|_2^2$
\STATE $\theta \gets \theta - \alpha\nabla_\theta(\mathcal{L}_\text{EDM} + \mathcal{L}_\text{phys})$
\end{algorithmic}
\end{algorithm}

We extend our post-training formula by utilizing our synthetic context $\boldsymbol{\hat{x}}$ to ensure that the generated output follows local structural constraints. To accomplish this, we propose two loss functions $\mathcal{L}_\text{clash}, \mathcal{L}_\text{pair}$ and train using the following combined loss function $\mathcal{L}_\text{phys}$:
\begin{equation}
    \mathcal{L}_\text{phys} = \alpha_\text{clash}\mathcal{L}_\text{clash} + \alpha_\text{pair}\mathcal{L}_\text{pair}
\end{equation}
where $\mathcal{L}_\text{clash}$ penalizes steric clashes and $\mathcal{L}_\text{pair}$ penalizes distorted short-range pairwise distances. $\alpha_\text{clash}$ and $\alpha_\text{pair}$ denote constant weights associated with each loss term. Implementations for these losses are described in Appendix \ref{sec:phys_loss}.

Ideally, to train this, we would unfreeze all generation steps, allowing the gradients from this loss to freely backpropagate into the model. However, in our experiments, this was found to be very computationally expensive and often led to out-of-memory (OOM) errors. Instead, we only consider unfreezing steps where the starting noise $\sigma$ satisfies $\sigma < 1$ to focus the training on refining local features. From the candidate steps that adhere to this criteria, we sample $N_\text{grad}$ steps to unfreeze. To avoid OOM on larger systems, we only apply the physical training component for systems with fewer than $N_\text{atom,max}$ atoms.

As $N_\text{grad}$ increases, direct finetuning is susceptible to gradient explosions \cite{clark2024draft}. To remedy this, we follow a solution proposed by \citet{wu2024drtune} and stop gradients to the intermediate state $\boldsymbol{x}$.

Finally, we add a novel modification to the denoising step to ensure convergence on the physical loss. Consider a naive implementation where frozen steps are frozen by disabling gradients around the EDM denoiser forward pass. Then for step $i$,
\begin{equation}
    \frac{\partial \boldsymbol{x}_{\sigma_{i + 1}}}{\partial \boldsymbol{x}_{\sigma_i}} = I + \eta\left(\frac{\sigma_{i + 1}}{\hat{\sigma}_i} - 1\right)\left(I - \frac{\partial D_\theta}{\partial \boldsymbol{x}_{\sigma_i}}\right)
\end{equation}
where $I$ is the identity matrix. Since gradients are disabled over $D_\theta$, we get
\begin{equation}
\label{eq:naive_grad}
    \frac{\partial \boldsymbol{x}_{\sigma_{i + 1}}}{\partial \boldsymbol{x}_{\sigma_i}} = \left(1 + \eta\left(\frac{\sigma_{i + 1}}{\hat{\sigma}_i} - 1\right)\right)I
\end{equation}
To avoid negating the gradient through frozen steps, the scalar coefficient in (\ref{eq:naive_grad}) must be positive, thus requiring that
\begin{equation}
    \frac{\sigma_{i + 1}}{\hat{\sigma}_i} > 1 - \frac{1}{\eta}
\end{equation}
This means that freezing certain denoising steps incurs a zero or negative gradient. For example, freezing the last step when $\eta \geq 1$ would result in $\sigma_{i + 1} / \hat{\sigma}_i = 0 \leq 1 - 1 / \eta$. If $\eta < 1$, the EDM sampler would understep the ODE and cause incomplete denoising, so in practice only $\eta \geq 1$ is used and the coefficient is never positive. To remedy this, we add line \ref{line:skip} of Algorithm \ref{alg:phys}, which restores gradients going through the skip connection of the denoiser. Note that this change does not change the final output value. However, it does change the gradient to
\begin{equation}
    \frac{\partial \boldsymbol{x}_{\sigma_{i + 1}}}{\partial \boldsymbol{x}_{\sigma_i}} = \left(1 + \eta\left(\frac{\sigma_{i + 1}}{\hat{\sigma}_i} - 1\right)(1 - c_\text{skip}(\hat{\sigma}_i))\right)I
\end{equation}
where $c_\text{skip}(\hat{\sigma}_i) = \sigma_\text{data}^2 / \left(\hat{\sigma}_i^2 + \sigma_\text{data}^2\right)$. Here, the scalar coefficient remains positive if
\begin{equation}
    \left(1 - \frac{1}{\eta}\right)\hat{\sigma}_i - \frac{\sigma_\text{data}^2}{\eta\hat{\sigma}_i} < \sigma_{i + 1}
\end{equation}
Since $\hat{\sigma}_i, \sigma_{i + 1} \geq 0$, all $\hat{\sigma}_i$ that satisfy
\begin{equation}
    (\eta - 1)\hat{\sigma}_i^2 < \sigma_\text{data}^2
\end{equation}
will result in the gradient being positive. For $\eta \leq 1$, all $\hat{\sigma}_i$ satisfy this, while for $\eta > 1$, the bound becomes $\hat{\sigma}_i < \sigma_\text{data} / \sqrt{\eta - 1}$. Given that $\sigma_\text{data} = 16$, this still encompasses all low noise levels for small values of $\eta$. Therefore, the restoration of the skip connection gradients ensures that the scalar coefficient remains positive, allowing the model to effectively optimize for $\mathcal{L}_\text{phys}$.

\subsection{Architecture}


We base our architecture on Protenix-v2 \cite{protenix-v2}, which comprises of an embedding trunk followed by a diffusion module that generates structures from noise. To adapt this for molecular dynamics, we follow \citet{feng2026biokinema} and insert temporal attention layers after each structural attention layer. For these layers, we use ALiBi \cite{press2022alibi} for positional encoding. This bias term, after softmax, induces a temporal proximity prior motivated by the exponential decay in temporal correlation found in overdamped Langevin Dynamics \cite{feng2026biokinema}. Since we interleave individual context and noisy frames for parallel training, we modify the bias term during training so that bias is only updated once every two frames.

\section{Experiments}

\begin{table*}[!t]
    \centering
    \caption{\textbf{Results on ATLAS.} Performance of protein MD and ensemble generation models on the ATLAS test set. SPARC-MD benchmark samples are generated via 3 independent replicates per system, each 100 ns long at 1 ns intervals. SPARC-MD-Base was only trained on teacher forcing; SPARC-MD-EDM was also post-trained, but only with self-generated rollouts; and SPARC-MD (Default) was post-trained on both self-generated rollouts and the physical training component. Best result for each metric is \textbf{bolded.}}
    \setlength{\tabcolsep}{3.25pt}
    \footnotesize
    \begin{tabular}{lcccccccccc}
        \toprule
        \multirow{2.5}{*}{Metric} & \multirow{2.5}{*}{ConfRover} & \multirow{2.5}{*}{STAR-MD} & \multirow{2.5}{*}{BioMD} & \multirow{2.5}{*}{BioKinema} & \multirow{2.5}{*}{ATMOS} & \multirow{2.5}{*}{BioEmu2} & \multirow{2.5}{*}{OriDynamics} & \multicolumn{3}{c}{\textbf{SPARC-MD}} \\
        \cmidrule(lr){9-11}
        & & & & & & & & Base & EDM & Default \\
        \midrule
        Pairwise RMSD $r$ $\uparrow$ & 0.51 & 0.52 & 0.70 & 0.80 & 0.76 & 0.73 & 0.83 & 0.86 & 0.88 & \textbf{0.89} \\
        Global RMSF $r$ $\uparrow$ & 0.64 & 0.56 & 0.76 & 0.82 & 0.78 & 0.82 & 0.86 & 0.84 & 0.85 & \textbf{0.88} \\
        Per-target RMSF $r$ $\uparrow$ & 0.85 & 0.86 & 0.91 & 0.90 & 0.88 & 0.88 & 0.86 & 0.91 & 0.91 & \textbf{0.92} \\
        \midrule
        Root Mean W2 Dist. $\downarrow$ & 2.66 & 2.85 & 2.19 & 2.25 & 2.25 & 2.47 & 2.37 & 1.99 & \textbf{1.97} & \textbf{1.97} \\
        $\hookrightarrow$ Trans. contrib. $\downarrow$ & -- & -- & 1.89 & 1.91 & 1.83 & 2.20 & 1.89 & 1.67 & 1.63 & \textbf{1.62} \\
        $\hookrightarrow$ Var. contrib. $\downarrow$ & -- & -- & 1.10 & 1.02 & 1.18 & 1.13 & 1.22 & \textbf{0.97} & 0.98 & 0.98 \\
        MD PCA W2 Dist. $\downarrow$ & 1.47 & 1.50 & 1.24 & 1.33 & 1.31 & 1.51 & 1.35 & 1.24 & 1.14 & \textbf{1.12} \\
        Joint PCA W2 Dist. $\downarrow$ & 2.23 & 2.33 & 1.82 & 1.82 & 1.88 & 2.18 & 1.88 & 1.59 & 1.49 & \textbf{1.46} \\
        \midrule
        Weak Contacts $J$ $\uparrow$ & 0.62 & 0.52 & 0.61 & 0.59 & 0.54 & 0.59 & 0.55 & \textbf{0.66} & \textbf{0.66} & \textbf{0.66} \\
        Transient Contacts $J$ $\uparrow$ & 0.37 & 0.37 & 0.46 & 0.41 & 0.37 & 0.42 & 0.32 & 0.46 & \textbf{0.48} & \textbf{0.48} \\
        Exposed Residue $J$ $\uparrow$ & 0.66 & 0.57 & 0.70 & 0.62 & 0.62 & 0.63 & 0.60 & 0.70 & \textbf{0.71} & \textbf{0.71} \\
        Exposed MI Matrix $\rho$ $\uparrow$ & 0.32 & 0.24 & \textbf{0.34} & 0.32 & 0.22 & 0.28 & 0.24 & \textbf{0.34} & \textbf{0.34} & \textbf{0.34} \\
        \midrule
        C$\alphaup$ Autocorrelation $r$ $\uparrow$ & 0.26 & -- & -- & 0.11 & 0.20 & 0.21 & -- & 0.46 & 0.39 & \textbf{0.48} \\
        VAMP-2 $r$ $\uparrow$ & 0.52 & -- & -- & 0.45 & 0.38 & \textbf{0.64} & -- & 0.56 & 0.61 & 0.59 \\
        \bottomrule
    \end{tabular}
    \label{tab:atlas}
\end{table*}

\subsection{Experimental Setup}
We trained on the ATLAS dataset \cite{atlas}, which includes simulations of 1387 single-chain proteins. Each protein system contains three replicates, each 100 ns long, with frames at 0.01 ns intervals. Each system is equilibrated before simulation using the CHARMM36m force field \cite{huang2017charmm36m} and the TIP3P water model \cite{tip3p}. During pretraining, we sample frame intervals $\tau$ (in ns) from $\ln(\tau) \sim U(\ln(0.2), \ln(5))$. However, during post-training, since we aim to simulate inference-time errors, we fix the interval to be the same as our chosen inference interval (1 ns).

For pretraining, we chose a context length of $h = 50$ and a block length of $k = 10$. We also follow Protenix-v2's default $\sigma_\text{data} = 16$ \cite{protenix-v2}. During post-training, we used $\sigma_\text{lo} = 3.2$, $\sigma_\text{hi} = 7.2$, and $N_\text{context} = 6$, which aligns the truncated noise schedule with the full inference noise schedule with $N = 20$ steps. For physically aware post-training, we chose $\alpha_\text{clash} = 8$ and $\alpha_\text{pair} = 8$ for our physical loss weights and unfreeze $N_\text{grad} = 1$ step.

We evaluated our model using the ATLAS test dataset, which consists of 82 protein systems. For each system, we generated three 100 ns trajectories at 1 ns intervals and compared them to the three replicates (subsampled to 1 ns intervals) given by the dataset. We tested three variants of SPARC-MD: SPARC-MD-Base, which is \textit{only} pretrained; SPARC-MD-EDM, which is post-trained, but only with self-generated rollouts and EDM loss; and SPARC-MD, which is post-trained and uses self-generated rollouts and the physical training component.

\subsection{ATLAS Results}
Our primary benchmark is the AlphaFlow ATLAS benchmark \cite{alphaflow}, which measures protein flexibility fidelity, distributional accuracy, and observables reproduction. In addition, we also propose two trajectory metrics, C$\alphaup$ autocorrelation $r$ and VAMP-2 $r$. C$\alphaup$ autocorrelation $r$ measures the correlation of per-mode decorrelation speeds between MD and generated trajectories. VAMP-2 $r$ measures the correlation between MD and the surrogate model in their ability to capture slow dynamic modes. These metrics describe the model's ability to reproduce trends in the temporal dynamics and kinetic rates of MD. More details are discussed in Appendix \ref{sec:traj_metrics}. We only evaluated trajectory metrics on ConfRover \cite{shen2025confrover}, BioKinema \cite{feng2026biokinema}, ATMOS \cite{shi2026atmos}, and BioEmu2 \cite{gastegger2026bioemu2} as these are the only MD models with released checkpoints. We used default inference parameters for all models.

\begin{figure}[!h]
    \centering
    \includegraphics[width=0.95\linewidth]{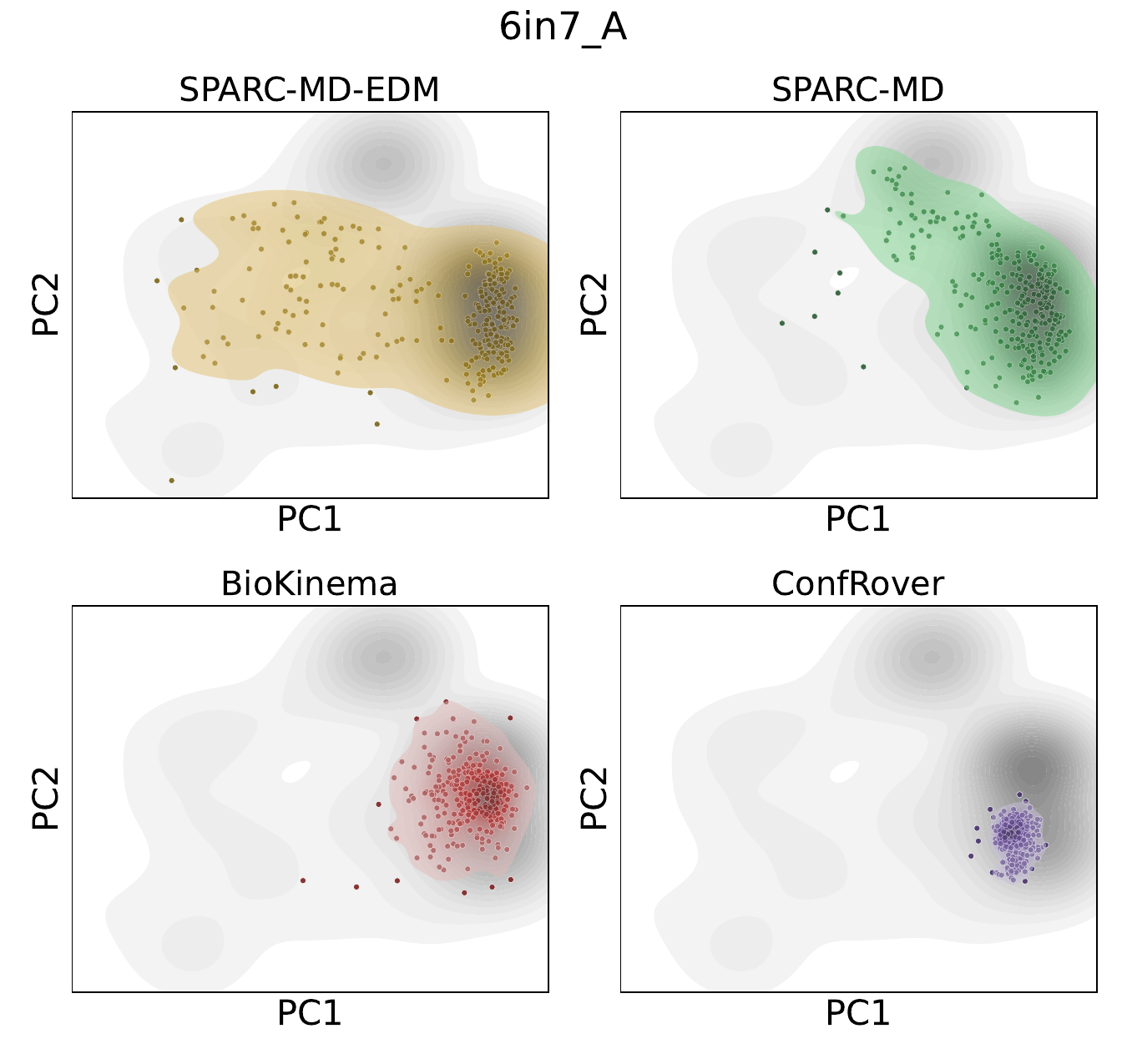}
    \includegraphics[width=0.95\linewidth]{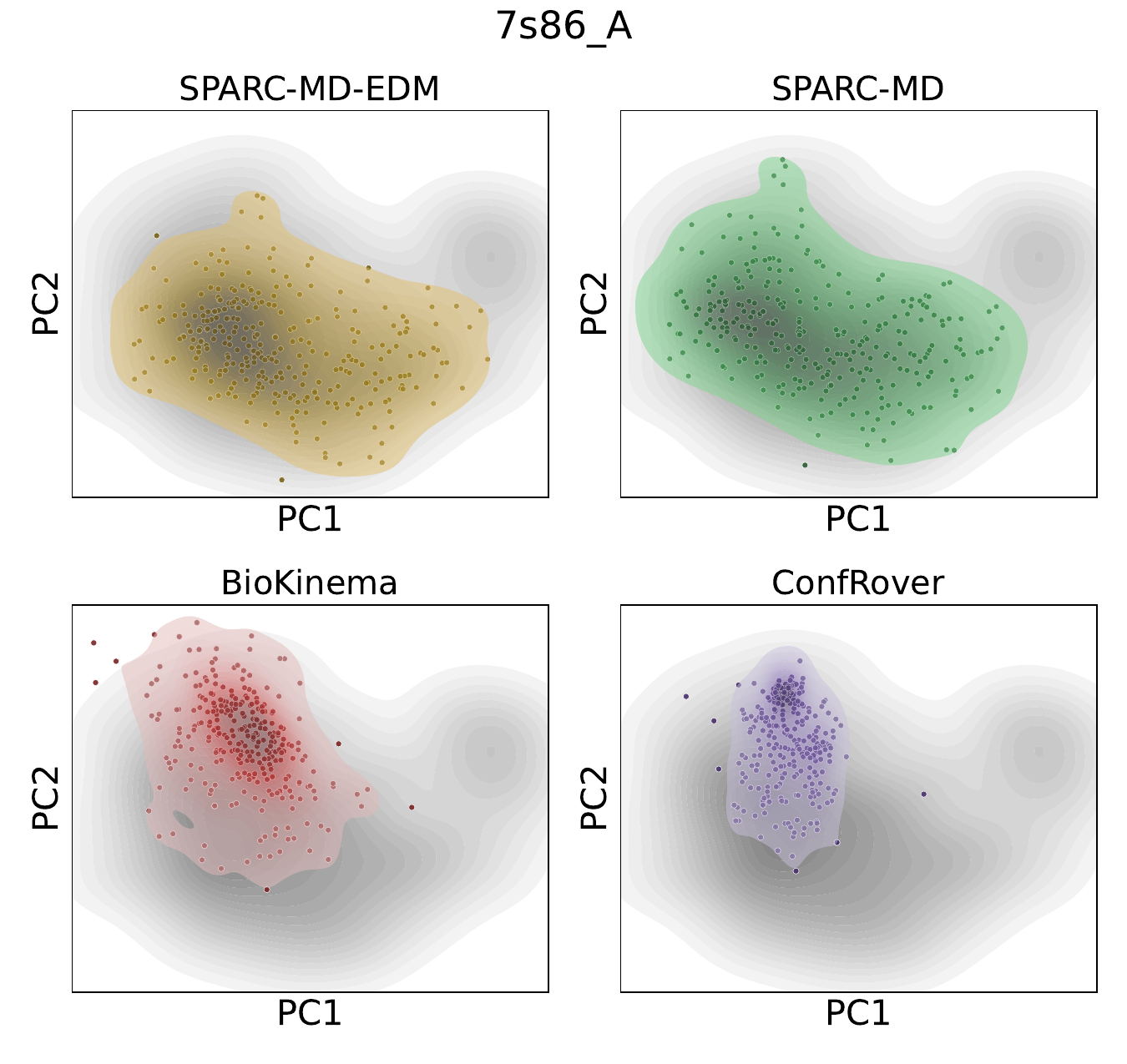}
    \caption{\textbf{Conformational coverage plots.} 2D principal component (PC) plots of conformational ensembles generated (in clockwise order) by SPARC-MD-EDM, SPARC-MD, ConfRover, and BioKinema. States achieved by the model over all three generated replicates (shown in blue) are projected onto the first two principal components of the MD ensemble (shown in gray). SPARC-MD demonstrates high conformational diversity and encounters fewer out-of-distribution states.}
    \label{fig:pc_plots}
\end{figure}

Our results in Table \ref{tab:atlas} demonstrate that our training method outperforms all previous methods and architectures in nearly all metrics. Furthermore, we show our physical training component and inclusion of a physical loss function leads to stronger overall ATLAS benchmark metrics as well as physical trajectory metrics after post-training. This is despite some models, such as BioKinema and OriDynamics, utilizing training datasets that are supersets of ATLAS. This improvement is especially apparent in certain crucial metrics: pairwise RMSD $r$ increased from 0.83 to 0.89 and joint PCA W2 distance decreased from 1.82 to 1.46. SPARC-MD-Base's results suggest that a naive autoregressive teacher forcing strategy suffices for the model to produce highly accurate and diverse ensembles. However, both EDM-only and physically aware post-training further improve on ensemble metrics, such as pairwise RMSD $r$, which increases to 0.88 and 0.89, respectively. In addition, both MD PCA W2 distance and joint PCA W2 distance decrease to 1.12 and 1.46, respectively. Figure \ref{fig:pc_plots} demonstrates the increase in distributional accuracy from the two-stage training method, with SPARC-MD-EDM and SPARC-MD exhibiting much broader conformational coverage of valid states than baseline methods.

Our results on trajectory metrics, C$\alpha$ autocorrelation $r$ and VAMP-2 $r$, suggest that teacher forcing alone with an EDM loss is sufficient for capturing time-lagged dynamics with high fidelity. We outperform all baselines on C$\alpha$ autocorrelation $r$ and all baselines except BioEmu2 on VAMP-2 $r$. Post-training can lead to further improvements, with VAMP-2 scores notably increasing from 0.56 to 0.61 and 0.59 for EDM-only and physically aware post-training, respectively. As shown by Table \ref{tab:traj}, this increase is primarily driven by a sudden decrease in the lag-24 VAMP-2 score for SPARC-MD-Base, while the lag-24 scores of SPARC-MD-EDM and SPARC-MD stayed constant relative to their lag-12 scores. However, there is no clear improvement for long-lag autocorrelation scores after post-training. This indicates that post-training substantially improves the model's ability to simulate collective joint slow-moving dynamics, though lagged dynamics along single principal modes remain difficult to reproduce.

Finally, we demonstrate that SPARC-MD achieves such results while also maintaining high throughput. As shown in Appendix \ref{sec:inference}, SPARC-MD is $1.57\times$ faster than baseline generative MD models due to its use of autoregressive block-wise generation, limited history length, and few denoising steps ($N = 20$).

\subsection{Physical Consistency Metrics}

\begin{table*}[t]
    \centering
    \caption{\textbf{Overview of physical consistency metrics.} Performance of protein MD models evaluated on a randomly sampled subset of 16 systems from the ATLAS test set. For each system, we generated three replicates of length 100 ns at 1 ns intervals. All results are means across all replicates and systems. Ground-truth MD values are shaded. For each reported metric, closer results to MD are better. Best result for each metric is \textbf{bolded.}}
    \setlength{\aboverulesep}{0pt}
    \setlength{\belowrulesep}{0pt}
    \begin{tabular}{l>{\columncolor[gray]{0.9}}cccccc}
        \toprule
        \multirow{2.5}{*}{Metric} & & \multirow{2.5}{*}{ConfRover} & \multirow{2.5}{*}{BioKinema} & \multicolumn{3}{c}{\textbf{SPARC-MD}} \btop\bbot \\
        \cmidrule(lr){5-7}
        & \multirow{-2.25}{*}{MD} & & & Base & EDM & Default \btop\bbot \\
        \midrule
        Energy MAD (kJ/mol) & 90.53 & $1.78 \times 10^8$ & 1386.08 & 9621.13 & 4255.39 & \textbf{409.54} \btop \\
        Energy Drift (kJ/mol) & 98.64 & $2.81 \times 10^9$ & 1584.74 & 78196.38 & 7794.82 & \textbf{523.79} \\
        Energy Outliers (\%) & 0.23 & 30.56 & 14.52 & 21.52 & 17.23 & \textbf{5.12} \bbot \\
        \midrule
        Clashscore & 0.67 & 70.72 & 14.78 & 30.38 & 26.14 & \textbf{12.41} \btop \\
        Thermal Bond Length Outliers (\%) & 0.003 & 2.56 & \textbf{0.06} & 0.55 & 0.41 & \textbf{0.06} \\
        Local State Validity (\%) & 100.00 & 0.17 & 32.33 & 14.71 & 19.50 & \textbf{69.02} \bbot \\
        \bottomrule
    \end{tabular}
    \label{tab:phys}
\end{table*}

We demonstrate the efficacy of our post-training method in Table \ref{tab:phys} on the physical quality of generated trajectories. We focus on two aspects of physically accurate MD: energy stability and local structural validity. Our energy stability metrics are (1) median absolute deviation (MAD), which measures the magnitude of energy fluctuations; (2) drift, which measures the magnitude of change in force-field energy over time; and (3) percent outliers, which measures the percent of frames with unphysical energy ``spikes.'' Our local structural validity metrics are (1) clashscore, which measures the rate of steric clashes; (2) thermal bond length outliers (TBLO), which measures the number of distorted bond lengths, accounting for temperature and force field; and (3) local state validity, which measures the rate of frames with no local unphysical artifacts, defined in our experiments to be steric clashes and bond breaks. Implementation details for these metrics are discussed in Appendix \ref{sec:phys_metrics}. All values should ideally match that of the MD reference. We used default inference parameters for all models.

\begin{figure}[!htb]
    \centering
    \includegraphics[width=\linewidth]{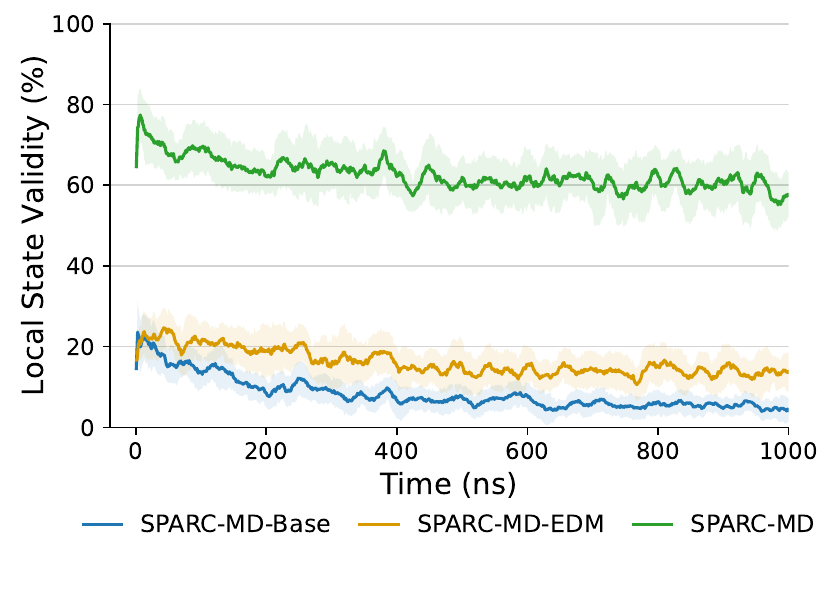}
    \caption{\textbf{Local State validity over time.} Mean local state validity percentage over 1 $\muup$s trajectories, for 16 ATLAS systems generated by SPARC-MD and variants. Bold line indicates 20 ns moving average, and the band shows standard deviation over all trajectories. Simulating inference-time errors is demonstrably effective at preventing structural degradation over time, and the physical training component is highly effective at maintaining structural validity.}
    \label{fig:val_time}
\end{figure}

Our results support two conclusions: first, the addition of physically aware post-training methods significantly improves SPARC-MD's energy stability, decreasing the median absolute deviation by 70\%, drift by 67\%, and occurrence of outliers by 65\% compared to baseline methods. Physically aware post-training also notably improves SPARC-MD's local geometric validity, with a 16\% drop in clashscore and $113\%$ increase in local state validity compared to baselines, though the number of bond outliers remain similar to BioKinema levels.

In addition, we see an increase in local state validity across long trajectories, with SPARC-MD-EDM reaching 19.50\% validity compared to SPARC-MD-Base's 14.71\%. Figure \ref{fig:val_time} demonstrates that the reason for this is that our rollout-style post-training strategy reduces the decline in structural validity caused by error accumulation and exposure bias. This trend is especially evident on the 1 $\muup$s trajectories where SPARC-MD-Base ends with a significantly lower structural validity rate compared to SPARC-MD-EDM. Therefore, we can conclude that simulating test-time errors during training is effective at reducing autoregressive error accumulation.

\subsection{Ablation Studies}
We conducted ablation studies on key design components to investigate the effects of individual design decisions. In this section, we test different setups of physically aware post-training. Additional ablations are described in Appendix \ref{sec:ablations}. All ablations are performed on the ATLAS dataset. We use the same sampling procedure of generating 3 replicates of 100 ns, each at 1 ns intervals. Due to the computational cost of running the entire ATLAS benchmark, we chose a subset of important metrics that illustrate the quality of individual design choices.

We ablate the physical training configuration as follows:

\textbf{Physical Loss Placement.} An alternative strategy for the physical loss is to use it as an auxiliary loss alongside $\mathcal{L}_\text{EDM}$. We ablate the placement of the physical loss by comparing the current placement on the denoising path to applying it on clean frame predictions from noisy frames alongside $\mathcal{L}_\text{EDM}$. We also test placing the physical loss in both locations (denoted as ``both'' in the table).

\textbf{Noise Limit.}
The current physical training component only unfreezes denoising steps with starting noise level $\sigma < 1$. We compare that setup with one without this limit (denoted as ``No Limit'' in the table).

\begin{table}[!htb]
    \centering
    \caption{\textbf{Physical training component ablation results on ATLAS benchmark subset and physical consistency metrics.} We compare different physical training component configurations. Default configuration is shaded. Best result for each metric is \textbf{bolded.}}
    \label{tab:ablate_phys_loc}
    \setlength{\tabcolsep}{2pt}
    \setlength{\aboverulesep}{0pt}
    \setlength{\belowrulesep}{0pt}
    \footnotesize
    \begin{tabular}{l>{\columncolor[gray]{0.9}}cccc}
        \toprule
        Metric & \makecell{SPARC-MD} & Auxiliary & Both & No Limit \btop\bbot \\
        \midrule
        Pairwise RMSD $r$ $\uparrow$ & \textbf{0.89} & 0.82 & 0.82 & 0.67 \btop \\
        Per-target RMSF $r$ $\uparrow$ & \textbf{0.92} & 0.90 & 0.90 & 0.80 \bbot \\
        \midrule
        Root Mean W2 Dist. $\downarrow$ & \textbf{1.97} & 2.05 & 2.13 & 4.32 \btop \\
        MD PCA W2 Dist. $\downarrow$ & \textbf{1.12} & 1.37 & 1.34 & 1.38 \\
        Joint PCA W2 Dist. $\downarrow$ & \textbf{1.46} & 1.65 & 1.69 & 3.57 \bbot \\
        \midrule
        E. MAD (kJ/mol) & \textbf{409.54} & 581.52 & 444.30 & 1017.74 \btop \\
        E. Drift (kJ/mol) & 523.79 & 552.72 & \textbf{350.49} & 2420.81 \\
        E. Outliers (\%) & \textbf{5.12} & 8.98 & 6.67 & 7.22 \bbot \\
        \midrule
        Clashscore & 12.41 & 18.71 & 16.84 & \textbf{11.54} \btop \\
        TBLO (\%) & 0.06 & 0.07 & \textbf{0.05} & 0.13 \\
        Loc. State Valid. (\%) & 69.02 & 41.08 & 53.50 & \textbf{76.92} \bbot \\
        \bottomrule
    \end{tabular}
\end{table}

Our results in Table \ref{tab:ablate_phys_loc} demonstrate that the current placement of the physical loss is best for preserving protein flexibility and distributional accuracy while ensuring structural plausibility and energy stability. Using the physical loss as an auxiliary loss is a less effective method to enforce the local structural validity of generated trajectories, with the explicit finetuning component outperforming the auxiliary loss setup by 68\% in local state validity. It is also less effective in ensuring energy stability with a 42\% increase in fluctuation magnitude and a 6\% increase in drift. In addition, although energy drift and bond outlier metrics improve when both the finetuning component and the auxiliary loss are applied, other physical, flexibility, and distributional metrics deteriorate, suggesting that direct finetuning generally outperforms using an auxiliary loss. Removing the cap on candidate noise levels leads to severe deterioration in ensemble reproduction accuracy and multiple physical consistency metrics, implying that limiting physically aware training to low noise levels is necessary for proper training.

\textbf{Loss Composition.} In addition, we ablate the composition of the physical loss. In Table \ref{tab:ablate_phys_loss}, we examine the effect of using both the clash and pair loss compared to using only one of either. We find that the clash loss successfully reduces clashscore but does not reduce bond length outliers, likely due to lack of gradient pressure, and vice versa for pair loss. We find that distributional accuracy improves when only one loss term is used, with improvements in two of the three metrics for each ablation, while flexibility fidelity remains largely the same. However, energy stability metrics suffer, with significant increases in energy fluctuation and drift. This is true despite the model with only the clash loss outperforming the default configuration in local state validity, suggesting that adherence to local structural constraints is insufficient to determine energy stability. In addition, this implies that clash loss is beneficial for local geometric validity while pair loss helps energy stability. We thus conclude that although the unified physical loss may lead to some underperformance in ensemble distributional fidelity compared to using only one component loss, the combined effect of the clash and pair losses produces more physically consistent and energetically stable dynamics.

\begin{table}[!htb]
    \centering
    \caption{\textbf{Physical loss ablation results on ATLAS benchmark subset and physical consistency metrics.} We compare different physical loss compositions for physically aware training. Default configuration is shaded. Best result for each metric is \textbf{bolded.}}
    \label{tab:ablate_phys_loss}
    \setlength{\tabcolsep}{4pt}
    \setlength{\aboverulesep}{0pt}
    \setlength{\belowrulesep}{0pt}
    \footnotesize
    \begin{tabular}{l>{\columncolor[gray]{0.9}}ccc}
        \toprule
        Metric & \makecell{SPARC-MD} & $\mathcal{L}_\text{clash}$ only & $\mathcal{L}_\text{pair}$ only \btop\bbot \\
        \midrule
        Pairwise RMSD $r$ $\uparrow$ & \textbf{0.89} & \textbf{0.89} & \textbf{0.89} \btop \\
        Per-target RMSF $r$ $\uparrow$ & \textbf{0.92} & \textbf{0.92} & 0.91 \bbot \\
        \midrule
        Root Mean W2 Dist. $\downarrow$ & 1.97 & \textbf{1.91} & 1.93 \btop \\
        MD PCA W2 Dist. $\downarrow$ & 1.12 & 1.13 & \textbf{1.09} \\
        Joint PCA W2 Dist. $\downarrow$ & 1.46 & \textbf{1.44} & 1.48 \bbot \\
        \midrule
        E. MAD (kJ/mol) & \textbf{409.54} & 5453.54 & 2176.87 \btop \\
        E. Drift (kJ/mol) & \textbf{523.79} & 5486.61 & 3428.32 \\
        E. Outliers (\%) & 5.12 & \textbf{4.85} & 15.69 \bbot \\
        \midrule
        Clashscore & \textbf{12.41} & 13.01 & 25.45 \btop \\
        TBLO (\%) & 0.06 & 6.73 & \textbf{0.05} \\
        Loc. State Valid. (\%) & 69.02 & \textbf{69.29} & 20.60 \bbot \\
        \bottomrule
    \end{tabular}
\end{table}

\section{Conclusion}
We present SPARC-MD, an all-atom protein MD model trained with our novel two-stage autoregressive training method. After a teacher forcing pretraining stage, we introduce an additional post-training stage where inference-time errors are simulated by denoising from partially noised frames. To enforce local physical constraints, we also add a novel physical training component where a custom physical loss is optimized via backpropagation through gradient-enabled denoising steps. With our training method, SPARC-MD achieves state-of-the-art performance on the ATLAS benchmark. In addition, SPARC-MD significantly outperforms current methods on energy stability, reducing median absolute deviation by \textbf{70\%} and drift by \textbf{67\%}. We also observed sizable declines in unphysical artifacts, like steric clashes, after enabling the physical loss during post-training, resulting in a local state validity rate $\bm{2.13\times}$ that of baselines. We believe that SPARC-MD is a strong foundation towards efficiently generating physically consistent protein dynamics at biologically relevant timescales.

\section*{Acknowledgements}
We would like to thank Google Cloud Platform and Modal for their support for this project by providing the necessary compute to run experiments, ablations, and evaluations. We also thank Alex Li for insightful discussions on conformational ensemble generation. 

\section*{AI Use Statement}
We used AI tools for coding and identifying relevant literature. However, they did not contribute to key or novel ideas proposed in this paper. We did not use AI tools for any text, equations, figures, or analysis in the paper. All work produced by AI was reviewed by the authors. We take responsibility for all work produced by generative AI.

\section*{Impact Statement}
Our work advances the field of machine learning and generative protein dynamics, which has many applications in computational biology and drug discovery. We believe that responsible usage and application of these methods can lead to impactful work in understanding protein structures, functions, and applications in other fields.

\bibliography{ref}
\bibliographystyle{icml2027}

\newpage
\appendix
\onecolumn
\section{Physical Loss Details}
\label{sec:phys_loss}
\textbf{Clash Loss.} This loss term penalizes steric clashes. Following modern structure scoring methods \cite{chen2010molprobity}, steric clashes are only evaluated between atoms that are more than three bonds apart. For each pair of atoms $i, j$, let their pairwise distance in the generated trajectory at frame $\tau$ be $d^\tau_{ij}$. We define the threshold for a clash of this atom pair $t_{ij}$ to be
\begin{equation}
    t_{ij} = \min\left\{r^\text{VDW}_i + r^\text{VDW}_j - \varepsilon_c, \ \rho_c\min\limits_{x_0^\tau \in \boldsymbol{x}_0} d^\tau_{0,ij} \right\}
\end{equation}
where $r^\text{VDW}_i, r^\text{VDW}_j$ are the Van der Waals radii of atoms $i, j$, $\varepsilon_c$ is tolerance for steric clash threshold, $\rho_c$ is a tolerance scale factor, and $d^\tau_{0,ij}$ is their pairwise distance at frame $x_0^\tau$, which is the $\tau$th frame in the ground-truth sample $\boldsymbol{x}_0$. In addition, we define a pairwise matrix $P$ where
\begin{equation}
    P_{ij} = \begin{cases}
        1 & \max\limits_{x_0^\tau \in \boldsymbol{x}_0} d^\tau_{0,ij} < r^c_i + r^c_j + \varepsilon_p \\
        0 & \text{otherwise}
    \end{cases}
\end{equation}
where $r^c_i, r^c_j$ are the covalent radii of $i, j$ and $\varepsilon_p$ is tolerance for bond distance threshold. This only includes pairwise interactions, so we use $P^3$ to include second- and third-degree interactions. Then the clash loss is
\begin{equation}
    \mathcal{L}_\text{clash} = \sum\limits_{i, j} \sum\limits_{\tau = 1}^L \mathbbm{1}\left(\left(P^3\right)_{ij} = 0\right)\left(\max\{0, \ t_{ij} - d^\tau_{ij}\}\right)^2
\end{equation}
where $L$ is the length of the trajectory sample and $\mathbbm{1}$ is the indicator function.

\textbf{Pair Loss.} Our pairwise loss penalizes bonded pairs of atoms in the same neighborhood whose pairwise distances are distorted. For this loss, we ensure that the pairwise lengths of first-degree interactions (representing bond lengths) and second-degree interactions (proxy for bond angles) between bonded atoms remain stable over time. We reuse $P$ (now denoted as $P_1$) from the above clash loss to indicate whether two atoms are bonded throughout the entire trajectory (first-degree interactions).
Further, define the indicator matrix $P_2$ for whether two atoms are exactly two bonds from each other (second-degree interactions):
\begin{equation}
    P_{2,ij} = \begin{cases}
        1 & P_{1,ij} = 0 \land \left(P_1^2\right)_{ij} > 0 \\
        0 & \text{otherwise}
    \end{cases}
\end{equation}
Define the threshold for pairwise interactions $t^{1,\text{lo}}_{ij}, t^{1,\text{hi}}_{ij}$ to be
\begin{align}
    t^{1,\text{lo}}_{ij} = \min\left\{\rho_{p,1}^\text{lo}\Bar{d}_{0,ij}, \ \min\limits_{x_0^\tau \in \boldsymbol{x}_0} d^\tau_{0,ij} \right\} \\
    t^{1,\text{hi}}_{ij} = \max\left\{\rho_{p,1}^\text{hi}\Bar{d}_{0,ij}, \ \max\limits_{x_0^\tau \in \boldsymbol{x}_0} d^\tau_{0,ij} \right\}
\end{align}
where $\Bar{d}_{0,ij}$ is the mean pairwise distance in the ground truth sample.
We define valid first-order interaction lengths to be within a scale factor $(\rho_{p,1}^\text{lo}, \rho_{p,1}^\text{hi})$ of $\Bar{d}_{0,ij}$. Similarly, define the threshold $t^{2,\text{lo}}_{ij}, t^{2,\text{hi}}_{ij}$ for second-degree interactions to be
\begin{align}
    t^{2,\text{lo}}_{ij} = \min\left\{\rho_{p,2}^\text{lo}\Bar{d}_{0,ij}, \min\limits_{x_0^\tau \in \boldsymbol{x}_0} d^\tau_{0,ij} \right\} \\
    t^{2,\text{hi}}_{ij} = \max\left\{\rho_{p,2}^\text{hi}\Bar{d}_{0,ij}, \max\limits_{x_0^\tau \in \boldsymbol{x}_0} d^\tau_{0,ij} \right\}
\end{align}
Similarly to first-order interactions, we define valid second-order interaction lengths to be within a scale factor $(\rho_{p,2}^\text{lo}, \rho_{p,2}^\text{hi})$ of $\Bar{d}_{0,ij}$. Then define the pair loss to be
\begin{equation}
\begin{aligned}
    \mathcal{L}_{\text{pair}} &= \sum\limits_{i, j} \sum\limits_{\tau = 1}^L \Big(P_{1,ij} \Big(\left(\max\left\{0, \ t^{1,\text{lo}}_{ij} - d^\tau_{ij}\right\}\right)^2 + \left(\max\left\{0, \ d^\tau_{ij} - t^{1,\text{hi}}_{ij}\right\}\right)^2\Big) \\
    & \quad + P_{2,ij}\Big(\left(\max\left\{0, \ t^{2,\text{lo}}_{ij} - d^\tau_{ij}\right\}\right)^2 + \left(\max\left\{0, \ d^\tau_{ij} - t^{2,\text{hi}}_{ij}\right\}\right)^2\Big)\Big)
\end{aligned}
\end{equation}
where $L$ is the length of the trajectory sample. This formulation thus ensures that pairwise lengths are only enforced over bonds that do not form or break throughout the subset of frames in the ground truth sample.

\newpage

\section{Trajectory Metrics}
\label{sec:traj_metrics}

While other metrics like pairwise RMSD $r$, root mean W2 distance, and weak contact $J$ measure how well a diffusion MD model generates trajectories whose states reproduce MD ensembles, they do not assess how accurately their kinetic behavior matches that of MD. To evaluate how well a model reproduces temporal dynamics and kinetics, we introduce two trajectory metrics that measure how closely generated trajectories follow MD in capturing dynamic behavior and timescales.

\textbf{C$\alphaup$ Autocorrelation $r$.} This metric measures whether principal motions in generated trajectories decorrelate at similar speeds as the same motions in reference trajectories. Construct the top 16 principal components from pooling the three corresponding MD replicates. Take the backbone atoms of both the reference and generated trajectories and project them onto those principal components. For each principal component $i$ and lag time $\tau \in \{6, 12, 24\}$, calculate
\begin{equation}
    \rho_i(\tau) = \frac{\frac{1}{T - \tau}\sum\limits_{t = 1}^{T - \tau}(x_{t,i} - \mu_i)(x_{t+\tau,i} - \mu_i)}{\frac{1}{T}\sum\limits_{t = 1}^T(x_{t,i} - \mu_i)^2}
\end{equation}
where $\mu_i$ is the trajectory mean for principal component $i$. Average across all principal components, lag times, and replicates to calculate the autocorrelation score for one system. Aggregate all scores for all systems and find the Pearson coefficient between scores from generated trajectories and those from reference trajectories.

\textbf{VAMP-2 $r$.} This metric measures whether the trajectory captures lagged dynamics. Using the same procedures as above, center and project both generated and reference trajectories onto the top 16 principal components of the reference ensemble. For each lag time $\tau \in \{6, 12, 24\}$, calculate the time-shifted matrices $X_0$ and $X_\tau$, which represent the projected trajectories shifted by 0 and $\tau$ frames, respectively. Then, calculate the Koopman matrix
\begin{equation}
    K = C_{00}^{-1/2}C_{0\tau}C_{\tau\tau}^{-1/2}
\end{equation}
where $C_{\ell_1\ell_2} = X_{\ell_1}^TX_{\ell_2}$. The VAMP-2 score is the squared Frobenius norm of $K$. Average across lag times and replicates to calculate a singular score per system, and calculate the Pearson coefficient between scores on generated vs. reference trajectories.

We see that SPARC-MD outperforms all models on C$\alpha$ autocorrelation $r$ on lag times of 6 and 12 ns. For 24 ns, all models perform poorly on this metric, with ATMOS being the highest at only 0.16. For VAMP-2 $r$, SPARC-MD outperforms all baselines except BioEmu2, which ties SPARC-MD for 6 ns lagtime and beats SPARC-MD at both 12 and 24 ns lagtimes. We hypothesize that BioEmu2's exceptional ability at capturing long timescale dynamics can have two possible reasons. One is that BioEmu2 was trained on a proprietary closed-source dataset reported to have orders of magnitude more data than ATLAS. Another possible reason is its ability to support very long timesteps of at least 1 $\muup$s, suggesting that BioEmu2 was trained on frames with very long timesteps and thus learned to isolate and reproduce slow dynamic modes.

\begin{table}[!htb]
    \centering
    \caption{\textbf{Breakdown of trajectory metrics.} Breakdown of trajectory metrics by lag time. Best result for each metric is \textbf{bolded.}}
    \label{tab:traj}
    \begin{tabular}{l@{\hspace{4pt}}cccccccc}
        \toprule
        \multirow{2.5}{*}{Metric} & \multirow{2.5}{*}{$\tau$ (ns)} & \multirow{2.5}{*}{ConfRover} &  \multirow{2.5}{*}{BioKinema} & \multirow{2.5}{*}{ATMOS} & \multirow{2.5}{*}{BioEmu2} & \multicolumn{3}{c}{\textbf{SPARC-MD}} \\
        \cmidrule(lr){7-9} & & & & & & Base & EDM & Default \\
        \midrule
        \multirow{3}{*}{C$\alphaup$ Autocorrelation $r$ $\uparrow$} & 6 & 0.35 & 0.19 & 0.20 & 0.28 & 0.46 & 0.46 & \textbf{0.52} \\
        & 12 & 0.10 & 0.11 & 0.19 & 0.15 & \textbf{0.43} & 0.34 & 0.39 \\
        & 24 & $-0.00$ & $-0.03$ & \textbf{0.16} & 0.02 & $-0.06$ & $-0.12$ & $-0.01$ \\
        \midrule
        \multirow{3}{*}{VAMP-2 $r$ $\uparrow$} & 6 & 0.47 & 0.36 & 0.40 & \textbf{0.58} & 0.55 & 0.57 & \textbf{0.58} \\
        & 12 & 0.48 & 0.37 & 0.26 & \textbf{0.63} & 0.54 & 0.52 & 0.49 \\
        & 24 & 0.35 & 0.38 & 0.41 &\textbf{ 0.64} & 0.29 & 0.52 & 0.49 \\
        \bottomrule
    \end{tabular}
\end{table}

\newpage

\section{Physical Consistency Metrics}
\label{sec:phys_metrics}

Our physical consistency metrics focus on two essential aspects of physically valid MD: energy stability and structural plausibility. For each system, we generate three replicates 100 ns long at 1 ns intervals.

\subsection{Energy Stability}
We aim to determine the degree of fluctuation and drift found in the force-field energy of generated trajectories. We added missing hydrogen atoms to the sidechains of each generated replicate and performed 100 energy minimization steps. The force field used is CHARMM36m \cite{huang2017charmm36m}, which is the force field used by ATLAS \cite{atlas}, and we used the implicit solvent GBSW \cite{im2003gbsw}, which is the default implicit solvent used by CHARMM36m. We include the following metrics:
\begin{itemize}
    \item \textbf{Median Absolute Deviation (MAD):} This metric measures the energy fluctuation of generated trajectories. For each replicate, find the median energy level $\Tilde{E}$ across the entire trajectory. Then, for each frame energy $E_i$, calculate $|E_i - \Tilde{E}|$ and find the median.
    \item \textbf{Drift:} This metric measures the energy drift of generated trajectories. For each replicate, find the median energy across the first 10 frames $\Tilde{E}_\text{start}$ and median energy across the last 10 frames $\Tilde{E}_\text{end}$. Then, find $|\Tilde{E}_\text{end} - \Tilde{E}_\text{start}|$.
    \item \textbf{Outlier (\%):} This metric finds the rate of large sudden deviations in energy, often corresponding to severe unphysical artifacts like steric clashes or bond breakages. For each replicate, let $\Tilde{E}_i$ be the median energy of all frames from timestamp $i - w$ to $i + w$, inclusive. Then, calculate $|E_i - \Tilde{E}_i|$ and find the median $\text{MAD}_\text{local}$. Identify all frame numbers $i$ where $|E_i - \Tilde{E}_i| > 4 \cdot \text{MAD}_\text{local}$ as outliers and calculate the percentage of frames that are outliers. For our experiments, we use $w = 5$.
    
    We use this alternative method of calculating the MAD as the prior method measures both global and local fluctuations in energy levels, while here we look only for large local fluctuations.
\end{itemize}

\subsection{Structural Plausibility}
These metrics measure the rates of unphysical artifacts that indicate that frames may not be physically valid.
\begin{itemize}
    \item \textbf{Clashscore:} This measures the rate of steric clashes per 1,000 atoms. This is scored with MolProbity \cite{chen2010molprobity}, with hydrogen atoms added in optimal locations with the \texttt{reduce} command.
    \item \textbf{Thermal Bond Length (TBLO):}  We introduce a bond outlier metric that measures the number of distorted bond lengths, accounting for deviations arising from thermal fluctuations. Let $r_0$ be the equilibrium bond length for a certain bond and let $r$ be the actual bond length. We model the potential energy of this bond to be an ideal oscillator. Thus, the harmonic potential of the bond as a function of the bond length is
    \begin{equation}
        V(r) = \frac{1}{2}k_b(r - r_0)^2
    \end{equation}
    where $k_b$ is the harmonic bond-stretching force constant of the specific bond. This constant is given by the force field. According to the Boltzmann distribution, the probability density of a bond vector is proportional to $e^{-V(r)/(RT)}$. Integrating over all possible bond vector orientations introduces a factor equal to the surface area of a sphere of radius $r$, which gives
    \begin{equation}
        p_\text{length}(r) \propto r^2e^{-\frac{k_b(r - r_0)^2}{2RT}}
    \end{equation}
    where $R$ is the ideal gas constant\footnote{We use $R$ here instead of $k_B$ as $k_b$ is given per mole.} and $T$ is the temperature of the system. Since bond lengths tend to fluctuate very little, we can approximate $r \approx r_0$ and drop the $r^2$ term. We can thus treat this as a Gaussian distribution and derive the standard deviation of the distribution of bond lengths $\sigma_T$ to be
    \begin{equation}
        \sigma_T = \sqrt{\frac{RT}{k_b}}
    \end{equation}
    A bond length outlier is any bond length that deviates more than $5\sigma_T$ from the bond length given in the crystal structure.
    \item \textbf{Local State Validity (\%):} The percentage of frames that satisfy local atomic geometries. A valid frame is defined as a frame without severe heavy-atom steric clashes (where $d_{ij} < r^\text{VDW}_i + r^\text{VDW}_j - 0.9$) and undesired heavy-atom bond breaks (where $d_{ij} > r^\text{covalent}_i + r^\text{covalent}_j + 0.45$ for bonded heavy atoms).
\end{itemize}

\subsection{Sampled Systems}
We used the following ATLAS systems for calculating physical consistency metrics: 6okd\_C, 6in7\_A, 7s86\_A, 6rwt\_A, 6yhu\_B, 6h49\_A, 6ono\_C, 7p46\_A, 6uof\_A, 6l34\_A, 6gus\_A, 7k7p\_B, 6xb3\_H, 7lp1\_A, 7bwf\_B, 7rm7\_A.

\newpage

\section{Additional Ablations}
\label{sec:ablations}

\textbf{Context Corruption Noise Level.} During post-training, the level of context corruption can significantly affect post-training dynamics. A higher level of context corruption more closely models inference-time errors but also gives the model more freedom to generate equally valid but different trajectories, which may negatively affect training dynamics. Therefore, we compare our default settings ($\sigma_\text{lo} = 3.2$, $\sigma_\text{hi} = 7.2$, $N_\text{context} = 6$) with \textbf{noise-low} ($\sigma_\text{lo} = 0.64$, $\sigma_\text{hi} = 1.6$, $N_\text{context} = 4$) and \textbf{noise-high} ($\sigma_\text{lo} = 16$, $\sigma_\text{hi} = 24$, $N_\text{context} = 8$). As shown in Table \ref{tab:ablate_noise}, we did not use physical losses for this ablation. We find that the noise level does not significantly change protein flexibility prediction accuracy, but our current hyperparameters lead to better distributional accuracy.

\begin{table}[!htb]
    \centering
    \caption{\textbf{Noise corruption level ablation results on limited ATLAS benchmark.} We compare three corruption noise level configurations $(\sigma_\text{lo}, \sigma_\text{hi})$ with corresponding denoising step count $N_\text{context}$. Default configuration is shaded. Best result for each metric is \textbf{bolded.}}
    \label{tab:ablate_noise}
    \setlength{\aboverulesep}{0pt}
    \setlength{\belowrulesep}{0pt}
    \begin{tabular}{l>{\columncolor[gray]{0.9}}ccc}
        \toprule
        Metric & SPARC-MD-EDM & Noise-low & Noise-high \btop\bbot \\
        \midrule
        Pairwise RMSD $r$ $\uparrow$ & \textbf{0.88} & \textbf{0.88} & 0.87 \btop \\
        Per-target RMSF $r$ $\uparrow$ & \textbf{0.91} & 0.90 & \textbf{0.91} \bbot \\
        \midrule
        Root Mean W2 Dist. $\downarrow$ & \textbf{1.97} & 2.08 & 2.01 \btop \\
        MD PCA W2 Dist. $\downarrow$ & \textbf{1.14} & 1.15 & 1.19 \\
        Joint PCA W2 Dist. $\downarrow$ & \textbf{1.49} & 1.69 & 1.58 \bbot \\
        \bottomrule
    \end{tabular}
\end{table}

\newpage

\section{Hyperparameters}
\begin{table}[H]
    \centering
    \caption{Model architecture and key training hyperparameters.}
    \label{tab:hyperparams}
    \begin{tabular}{cc}
        \toprule
        Parameter & Value \\
        \midrule
        Single-residue representation dimension & 384 \\
        Pairwise-residue representation dimension & 256 \\
        Single-atom representation dimension & 128 \\
        Pairwise-atom representation dimension & 16 \\
        Number of recycles & 10 \\
        \midrule
        Number of encoder blocks & 3 \\
        Number of transformer blocks & 24 \\
        Number of decoder blocks & 3 \\
        $\beta$ (temporal bias) & 0.5 \\
        \midrule
        Maximum training system size (tokens) & 640 \\
        $\sigma_\text{data}$ & 16 \\
        Learning rate & 0.0001 \\
        Pretraining steps & 6000 \\
        Post-training steps & 2000 \\
        Warmup steps & 200 \\
        Exponential moving average & 0.999 \\
        Batch size & 4 \\
        Context length & 50 \\
        Block length & 10 \\
        Starting noise range $\sigma_\text{lo}$ / $\sigma_\text{hi}$ & 3.2 / 7.2 \\
        Number of context denoising steps $N_\text{context}$ & 6 \\
        \midrule
        $\alpha_\text{clash}$ / $\alpha_\text{pair}$ & 8 / 8 \\
        Number of unfrozen gradient steps $N_\text{grad}$ & 1 \\
        Maximum atom count for physical training component $N_\text{atom,max}$ & 4000 \\
        \midrule
        $p_\text{mean}$ / $ p_\text{std}$ & $-1.2$ / 1.5 \\
        $\sigma_\text{min}$ / $\sigma_\text{max}$ & 0.0004 / 160 \\
        Number of denoising steps $N$ & 20 \\
        $\eta$ & 1 \\
        $\lambda$ & 1.25 \\
        $\gamma_0$ & 0.8 \\
        \midrule
        $\varepsilon_c$ & 0.6 \\
        $\varepsilon_p$ & 0.45 \\
        $\rho_c$ & 0.95 \\
        $\rho_{p,1}^\text{lo}$ / $\rho_{p,1}^\text{hi}$ & 0.93 / 1.07 \\
        $\rho_{p,2}^\text{lo}$ / $\rho_{p,2}^\text{hi}$ & 0.9 / 1.1 \\
        \bottomrule
    \end{tabular}
\end{table}

\newpage

\section{Additional Results}
\subsection{Runtime Comparison}
\label{sec:inference}
\begin{figure}[!htb]
    \centering
    \includegraphics[width=0.6\linewidth]{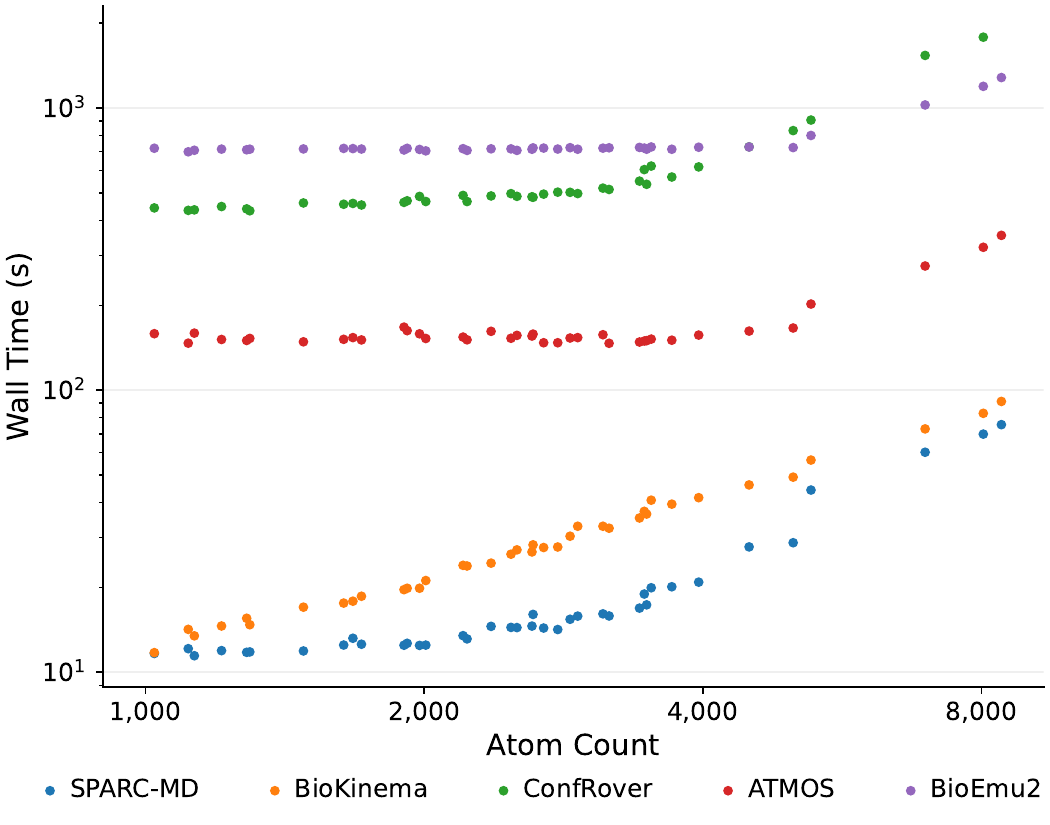}
    \caption{Inference time scaling for ConfRover, BioKinema, ATMOS, BioEmu2, and SPARC-MD. ConfRover data for 6idx\_A not included due to OOM.}
    \label{fig:inference}
\end{figure}

We tested the inference speed of SPARC-MD against ConfRover, BioKinema, ATMOS, and BioEmu2. For all models, we generated one 100 ns trajectory at 1 ns intervals for each of the 39 systems in the ATLAS validation set. We used default generation hyperparameters for all models. Aggregate metrics are found in Table \ref{tab:inference} and scaling relationships are found in Figure \ref{fig:inference}. All experiments were run with a single NVIDIA RTX 6000. We find that SPARC-MD is significantly faster than baselines.
\begin{table}[!htb]
    \centering
    \caption{\textbf{Trajectory generation runtime comparison.} Mean inference time comparison for generating 100 ns trajectories across all ATLAS validation set systems. Best result for each metric is \textbf{bolded.}}
    \label{tab:inference}
    \begin{tabular}{lc}
        \toprule
        Model & Wall Time (s) \\
        \midrule
        ConfRover\textsuperscript{1} & 580.59 \\
        BioKinema & 31.54 \\
        ATMOS & 167.79 \\
        BioEmu2 & 753.61 \\
        SPARC-MD & \textbf{20.10} \\
        \bottomrule
    \end{tabular}
    \vspace{4pt}
    \parbox{\linewidth}{\centering\footnotesize\textsuperscript{1} Data for 6idx\_A not included due to OOM.}
\end{table}

\newpage

\subsection{Conformational Coverage}
The following are additional PC maps that visualize the conformational coverage of different methods. They are constructed with the same methodology as described by Figure \ref{fig:pc_plots}. SPARC-MD covers many conformations within the MD ensemble while reducing coverage outside of it.

\begin{figure}[!htb]
    \centering
    \begin{minipage}{0.49\linewidth}
        \centering
        \includegraphics[width=\linewidth]{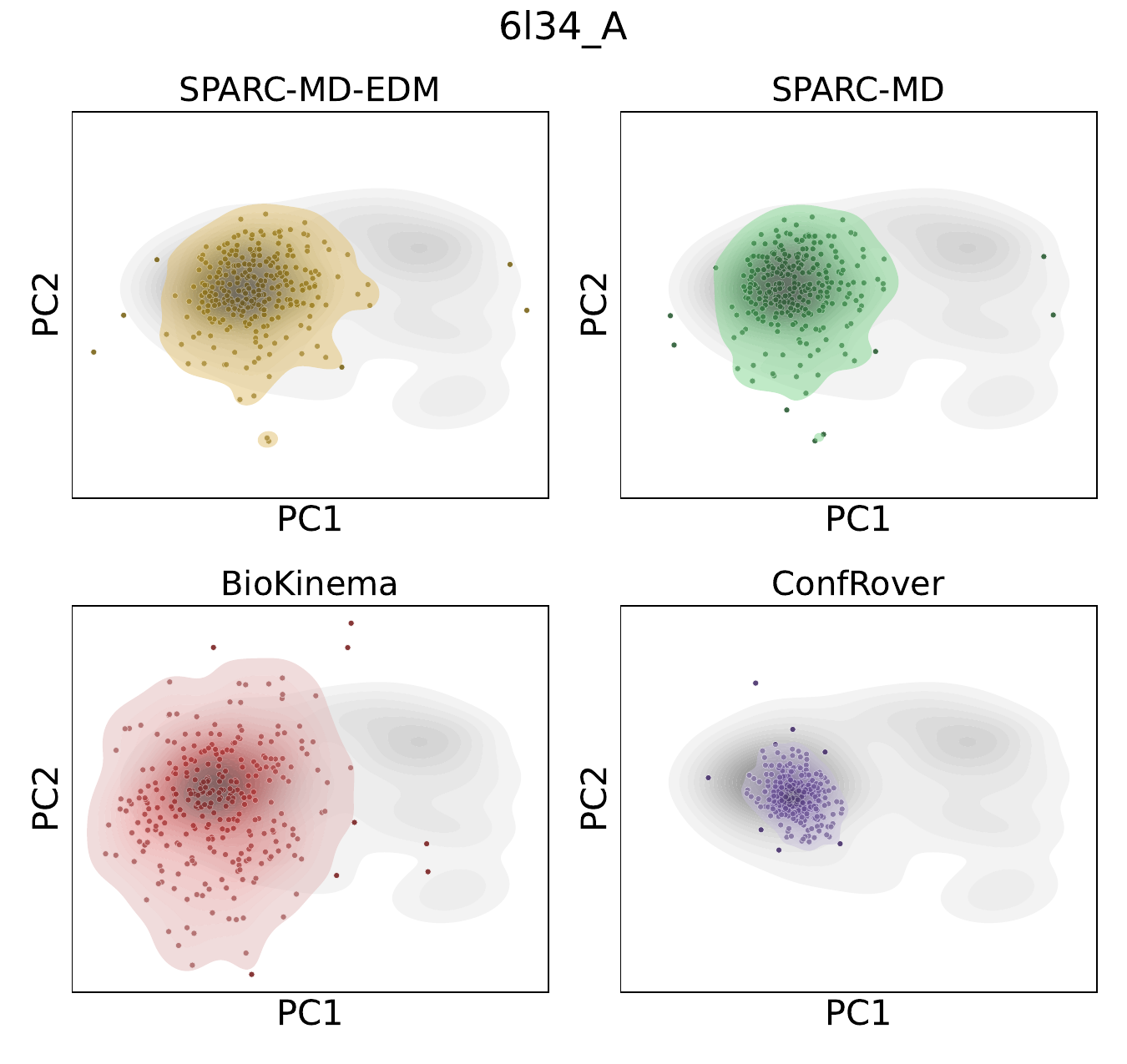}
    \end{minipage}
    \hfill
    \begin{minipage}{0.49\linewidth}
        \centering
        \includegraphics[width=\linewidth]{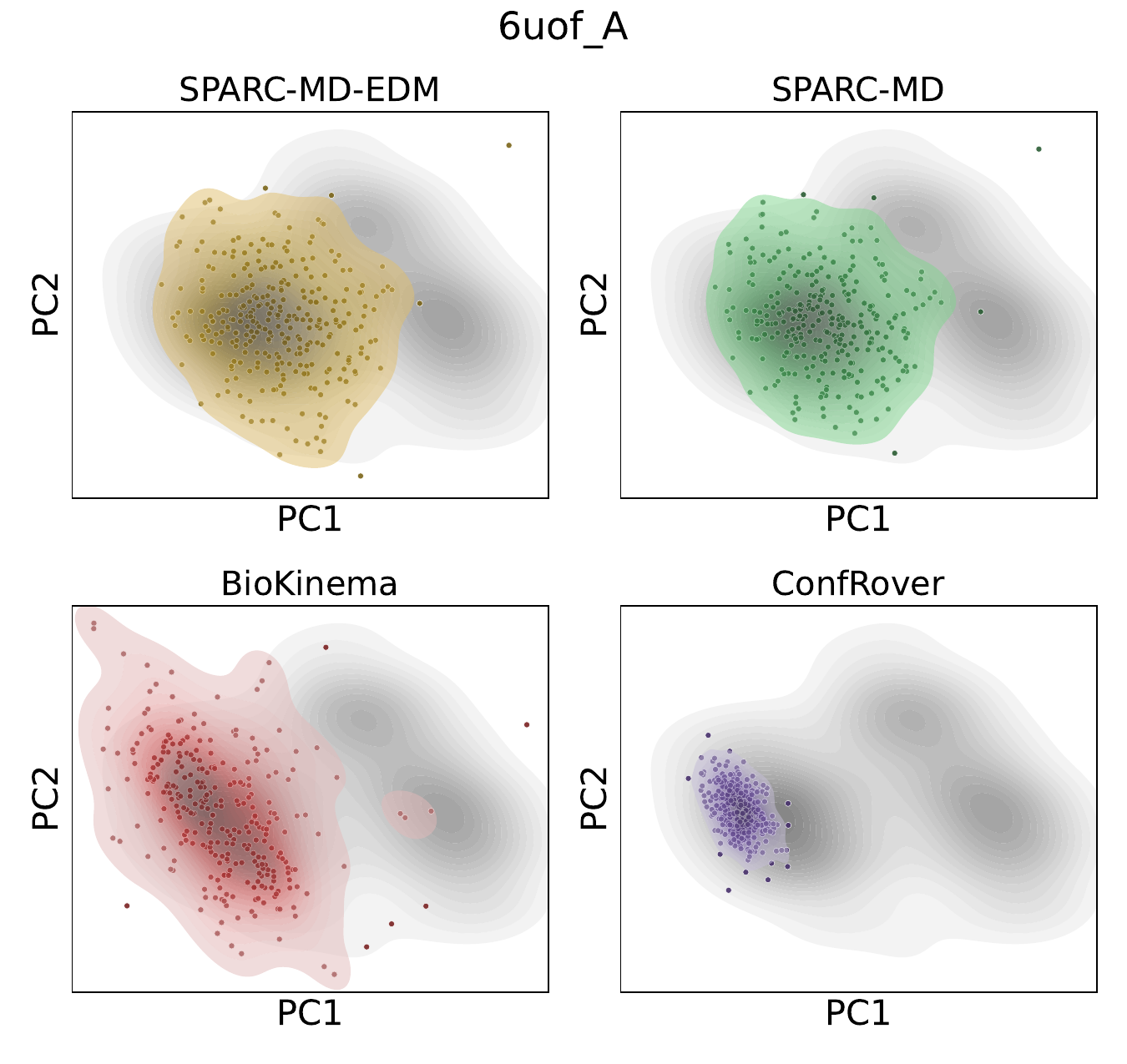}
    \end{minipage}

    \vspace{0.5em}

    \begin{minipage}{0.49\linewidth}
        \centering
        \includegraphics[width=\linewidth]{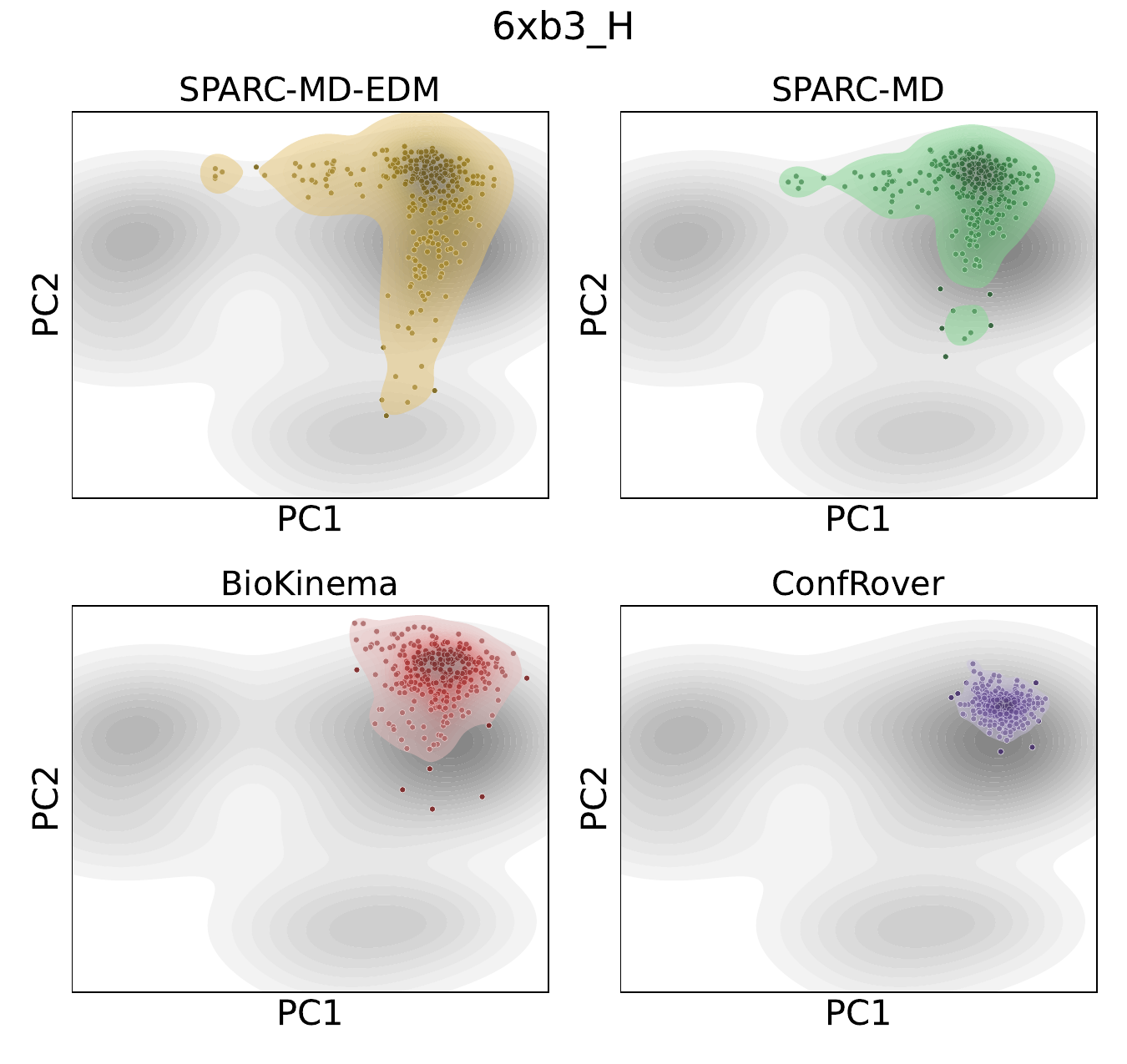}
    \end{minipage}
    \hfill
    \begin{minipage}{0.49\linewidth}
        \centering
        \includegraphics[width=\linewidth]{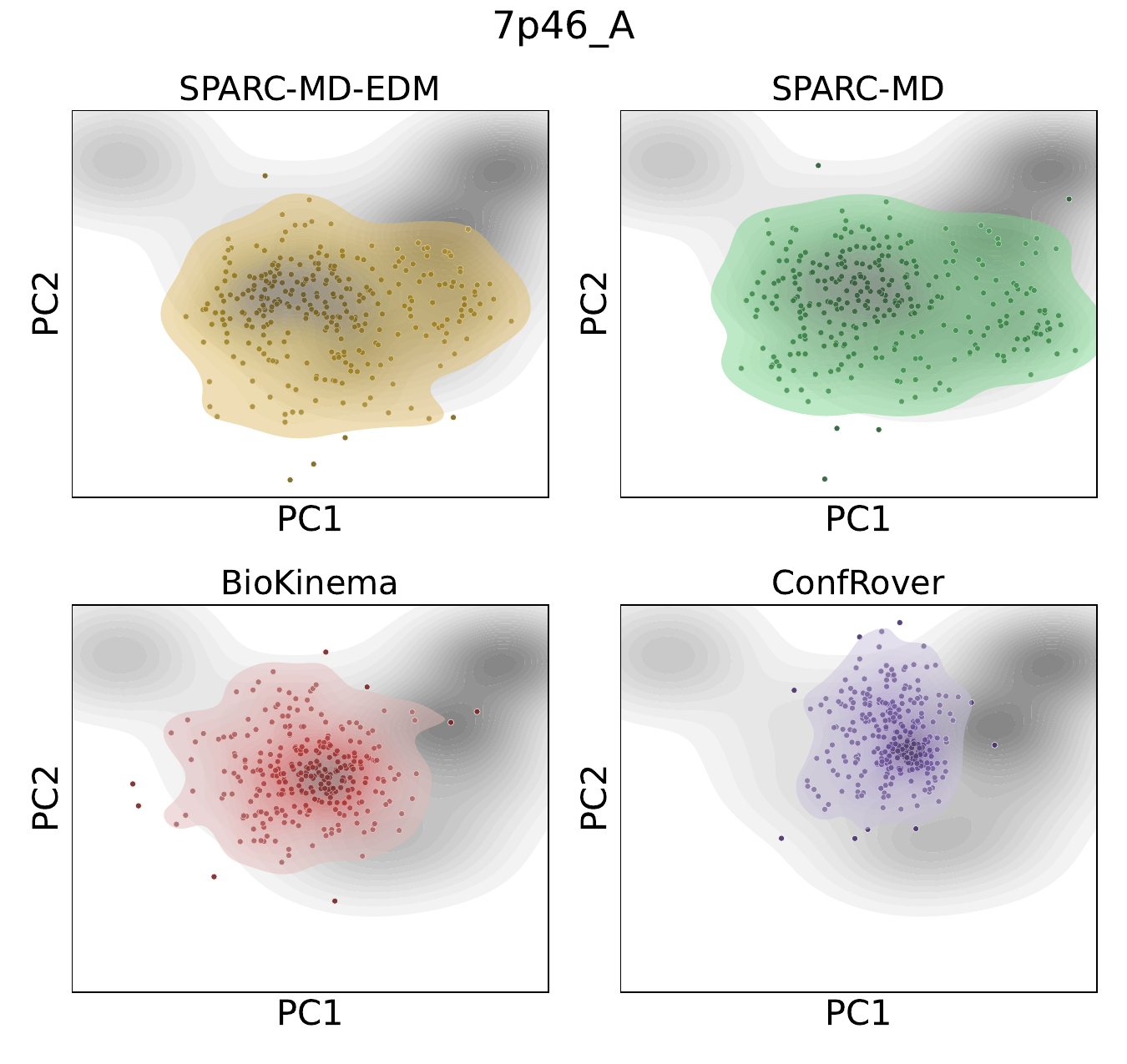}
    \end{minipage}

    \caption{2D PC plots of 6l34\_A, 6uof\_A, 6xb3\_H, and 7p46\_A.}
    \label{fig:more_pc_plots}
\end{figure}

\newpage

\subsection{Contact Maps}
The following are residue contact maps produced by SPARC-MD which visualize the probability of two residues being in contact with each other at any time in the trajectory. Two residues are in contact if their C$\alphaup$ atoms are less than 8~\r{A} apart. The first row consists of generated trajectories and the second row consists of MD replicates. All trajectories are 100 ns long at 1 ns intervals. SPARC-MD successfully replicates the contact behavior of MD.

\begin{figure}[!htb]
    \centering
    \includegraphics[width=0.8\linewidth]{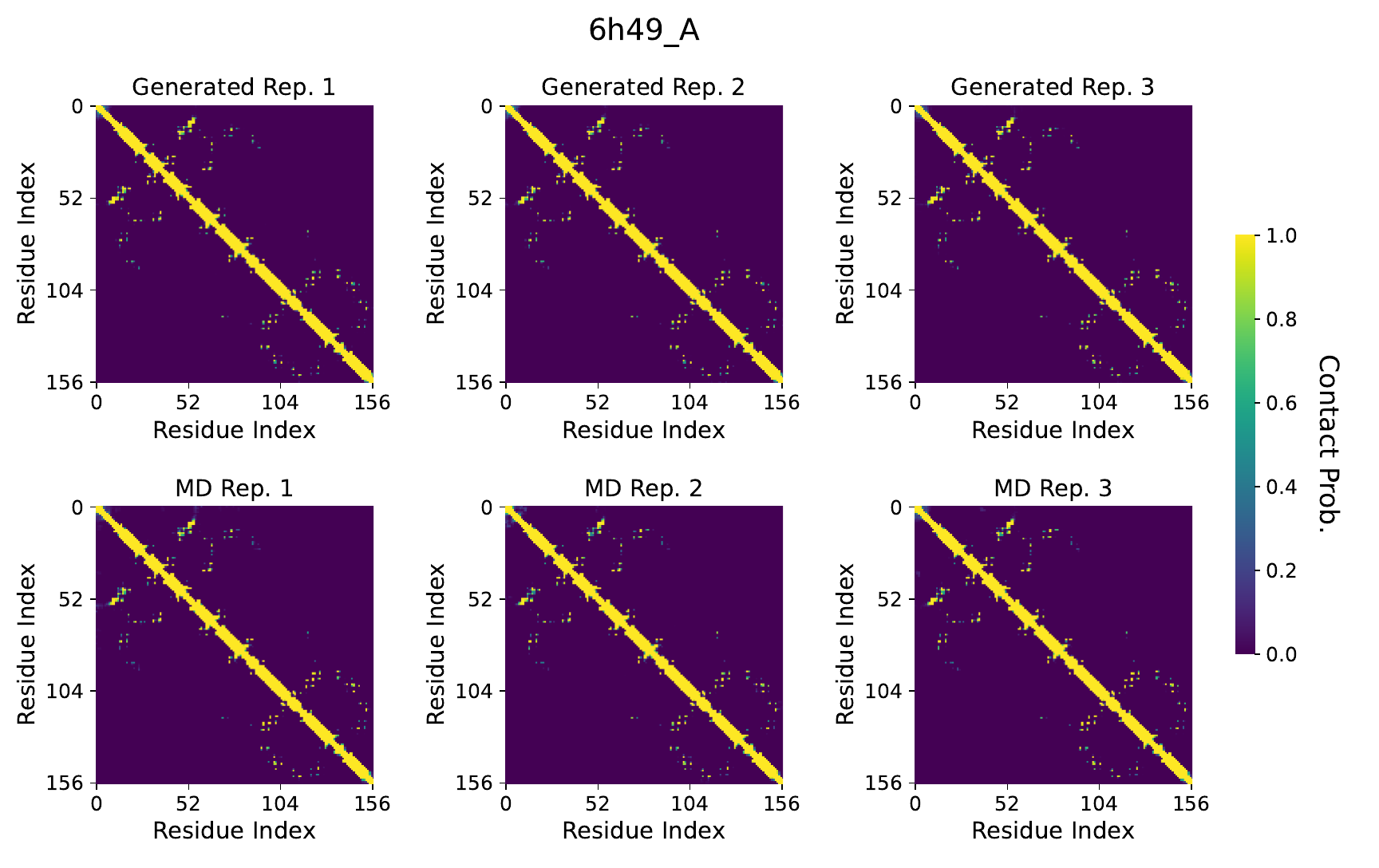}
    \caption{Contact map for 6h49\_A.}
    \label{fig:6h49_A_contact}
\end{figure}

\begin{figure}[!htb]
    \centering
    \includegraphics[width=0.8\linewidth]{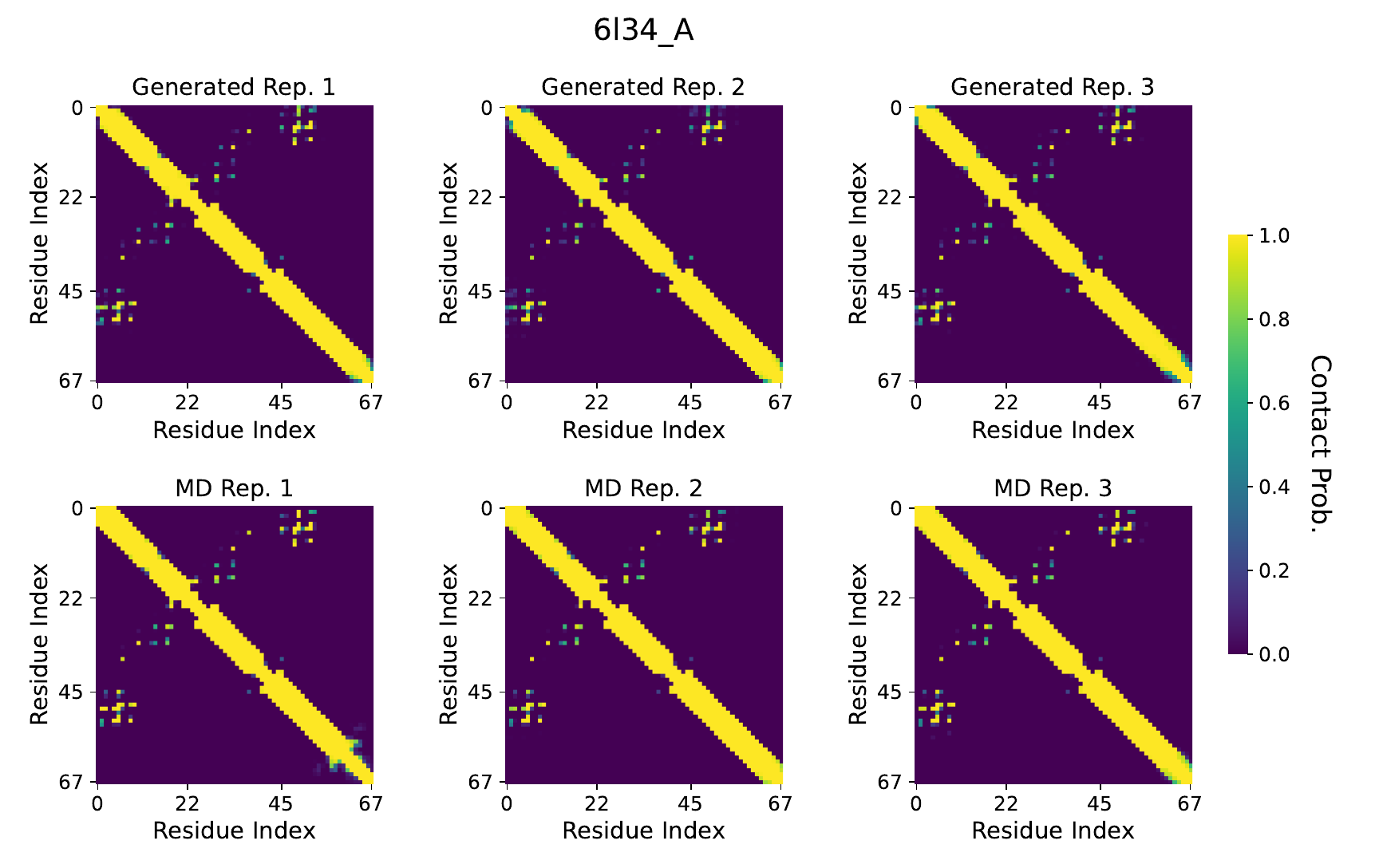}
    \caption{Contact map for 6l34\_A.}
    \label{fig:6l34_A_contact}
\end{figure}

\begin{figure}[!htb]
    \centering
    \includegraphics[width=0.8\linewidth]{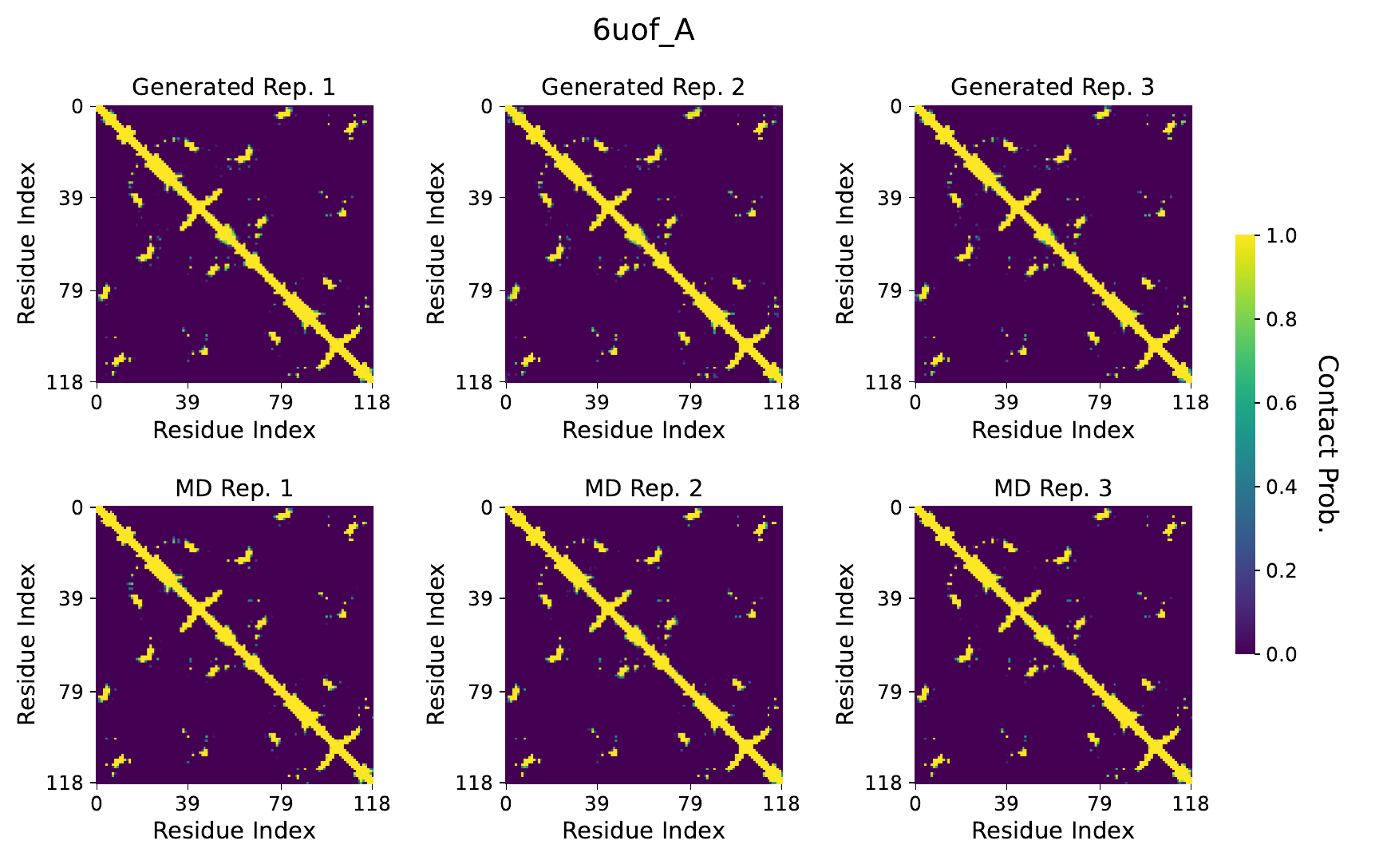}
    \caption{Contact map for 6uof\_A.}
    \label{fig:6uof_A_contact}
\end{figure}

\begin{figure}[!htb]
    \centering
    \includegraphics[width=0.8\linewidth]{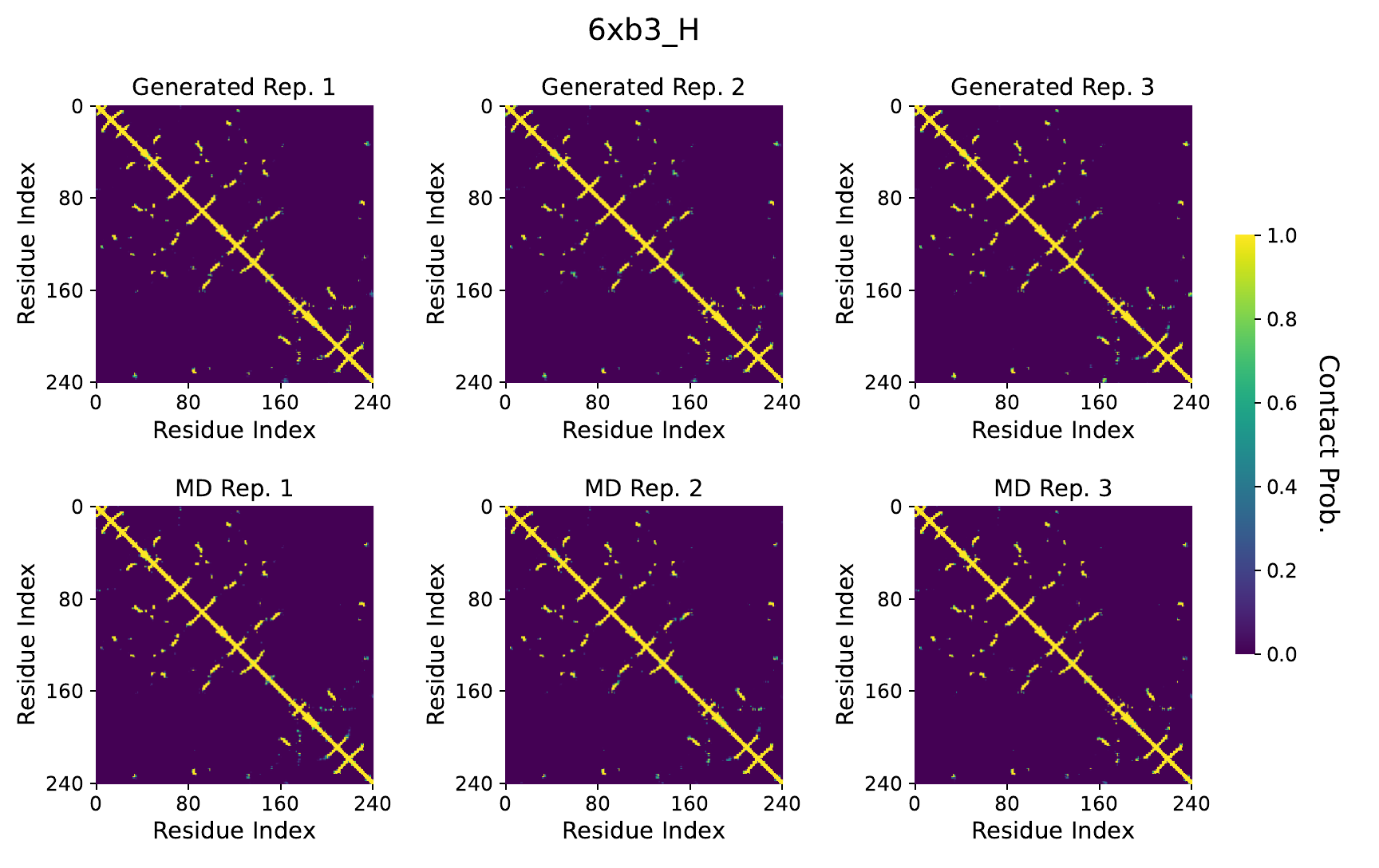}
    \caption{Contact map for 6xb3\_H.}
    \label{fig:6xb3_H_contact}
\end{figure}

\begin{figure}[!htb]
    \centering
    \includegraphics[width=0.8\linewidth]{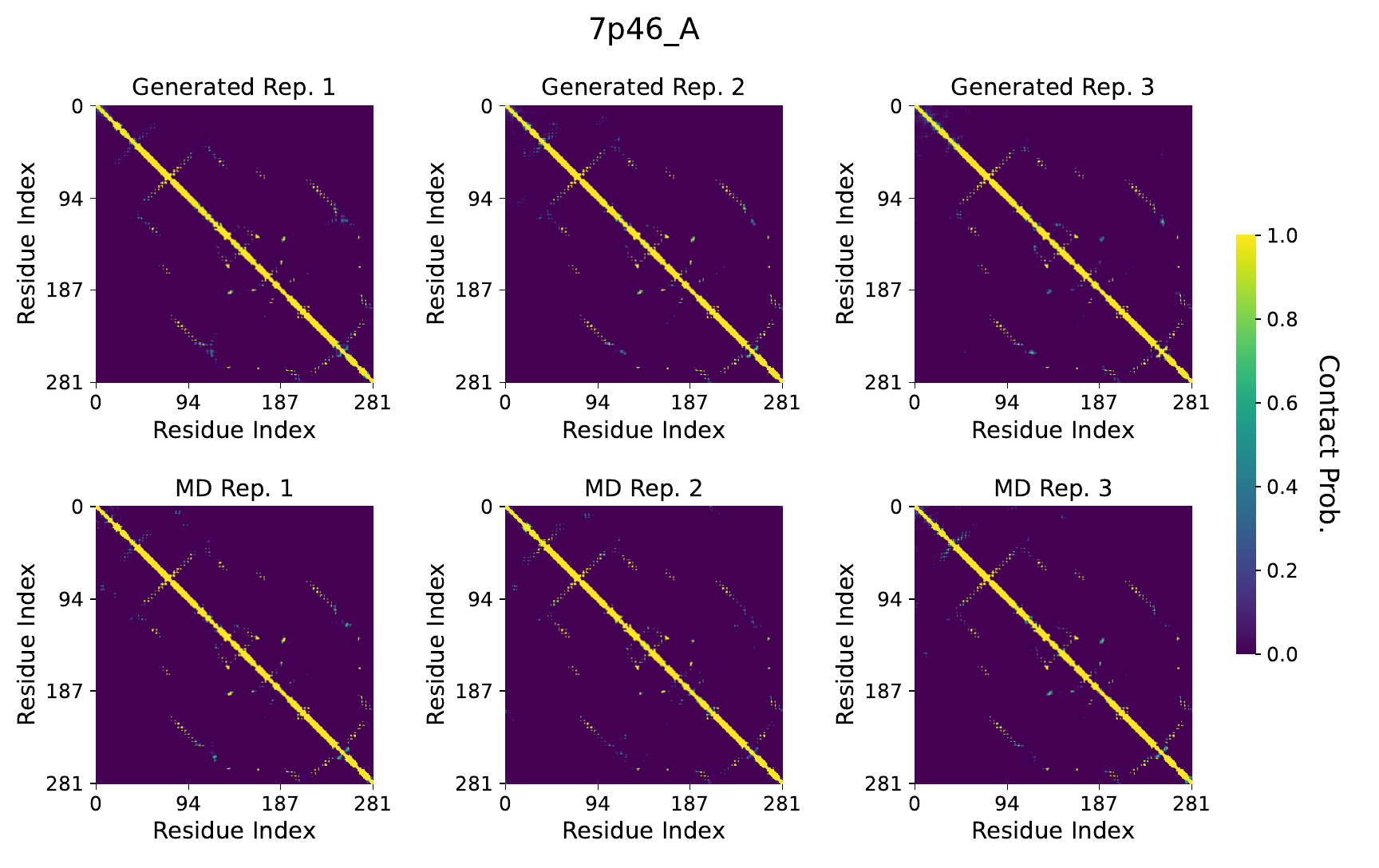}
    \caption{Contact map for 7p46\_A.}
    \label{fig:7p46_A_contact}
\end{figure}

\begin{figure}[!htb]
    \centering
    \includegraphics[width=0.8\linewidth]{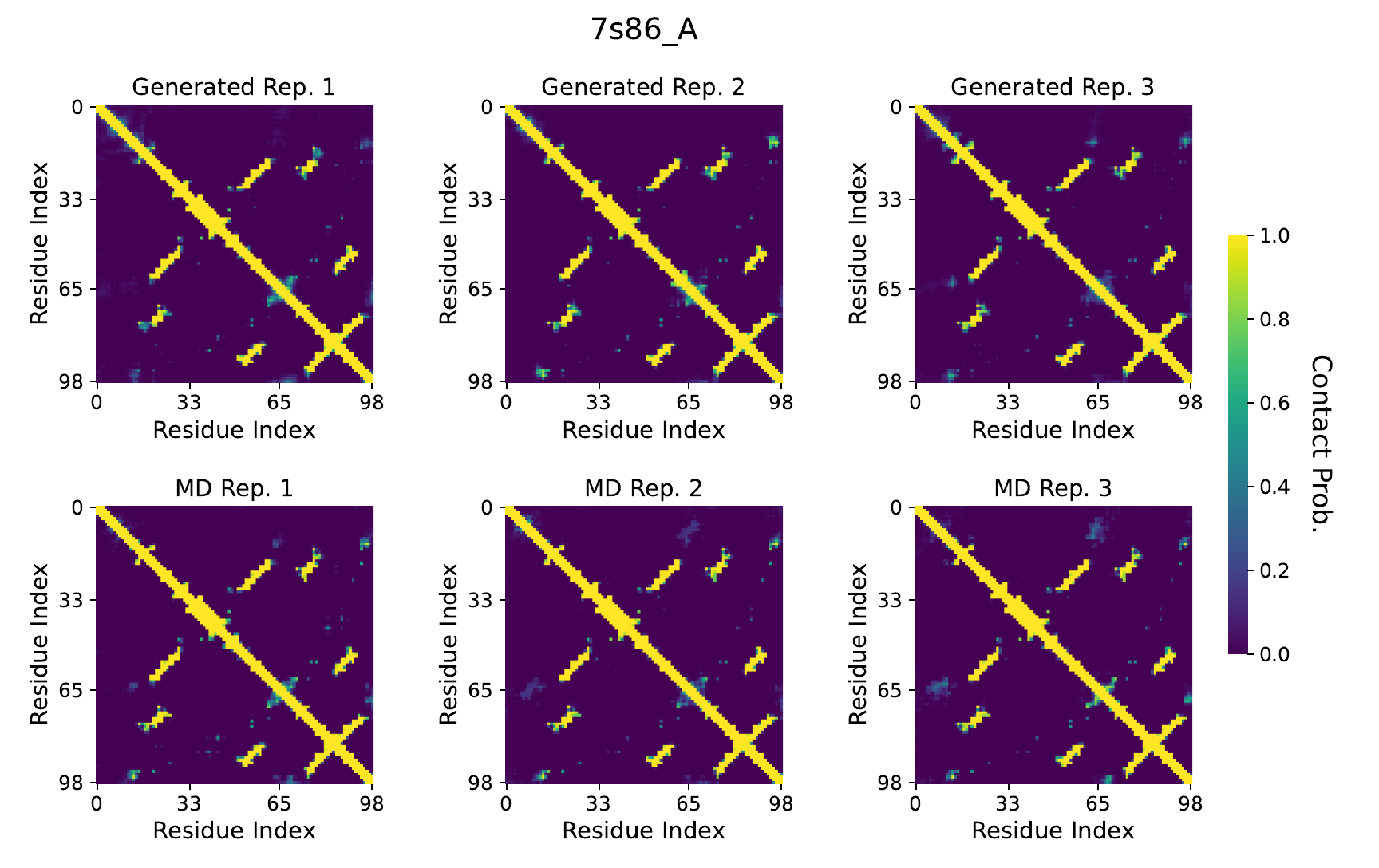}
    \caption{Contact map for 7s86\_A.}
    \label{fig:7s86_A_contact}
\end{figure}

\clearpage

\subsection{RMSF Plots}
The following are root-mean square fluctuation (RMSF) plots for backbone (C$\alphaup$) atoms, including RMSFs for all SPARC-MD-generated trajectories (G1 to G3) and MD replicates (R1 to R3). All trajectories are 100 ns long at 1 ns intervals. SPARC-MD reproduces the RMSFs of backbone atoms faithfully, though accuracy decreases for highly flexible atoms.

\begin{figure}[!htb]
    \centering
    \begin{minipage}{0.49\linewidth}
        \centering
        \includegraphics[width=\linewidth]{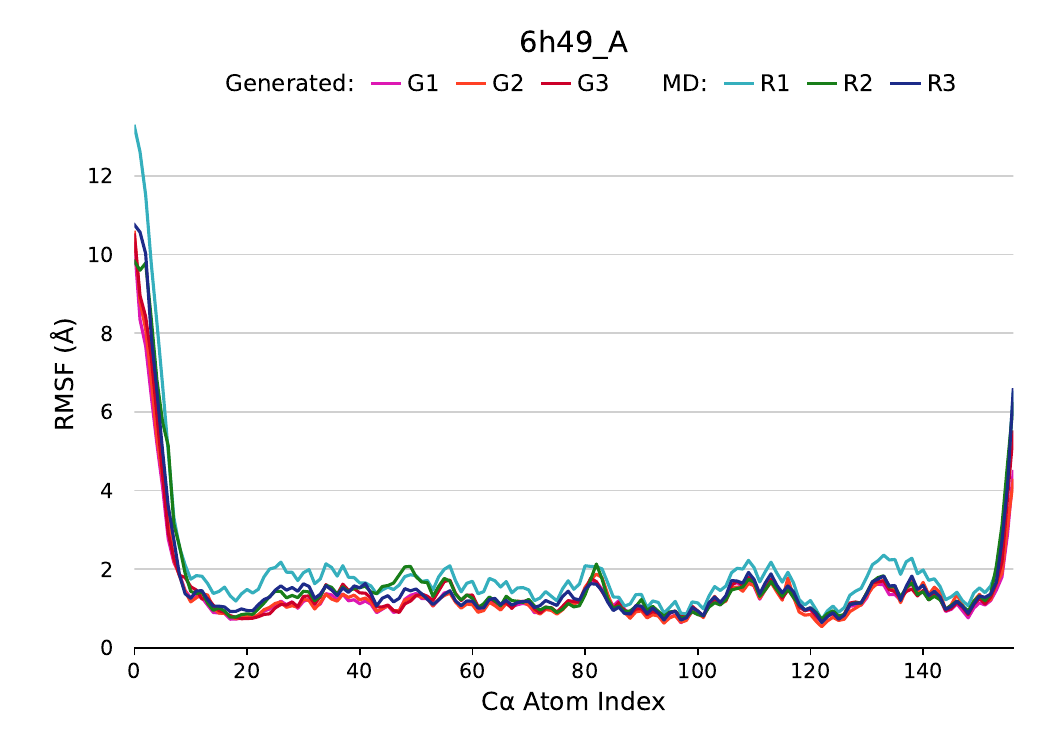}
    \end{minipage}
    \hfill
    \begin{minipage}{0.49\linewidth}
        \centering
        \includegraphics[width=\linewidth]{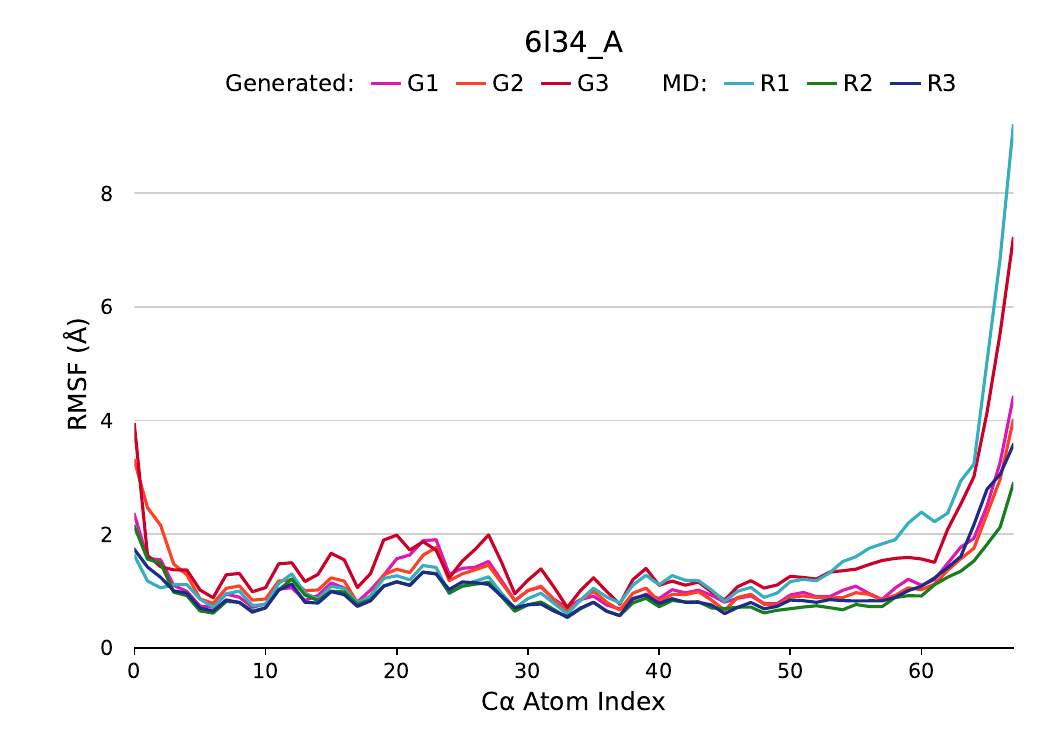}
    \end{minipage}

    \vspace{0.5em}
    
    \begin{minipage}{0.49\linewidth}
        \centering
        \includegraphics[width=\linewidth]{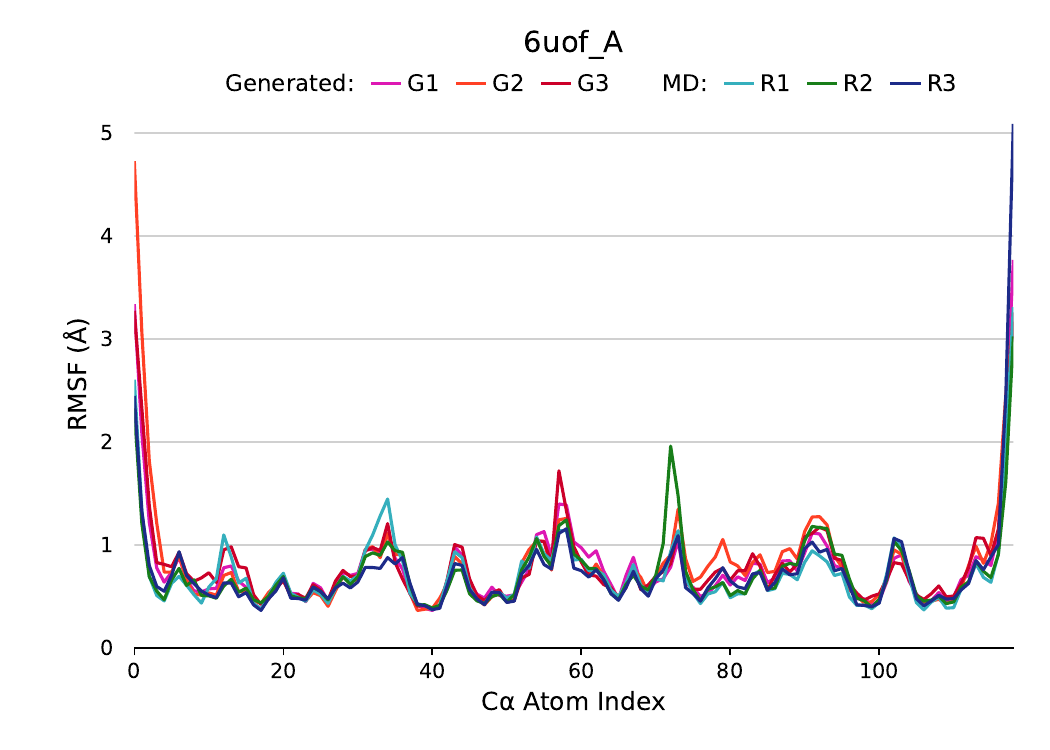}
    \end{minipage}
    \hfill
    \begin{minipage}{0.49\linewidth}
        \centering
        \includegraphics[width=\linewidth]{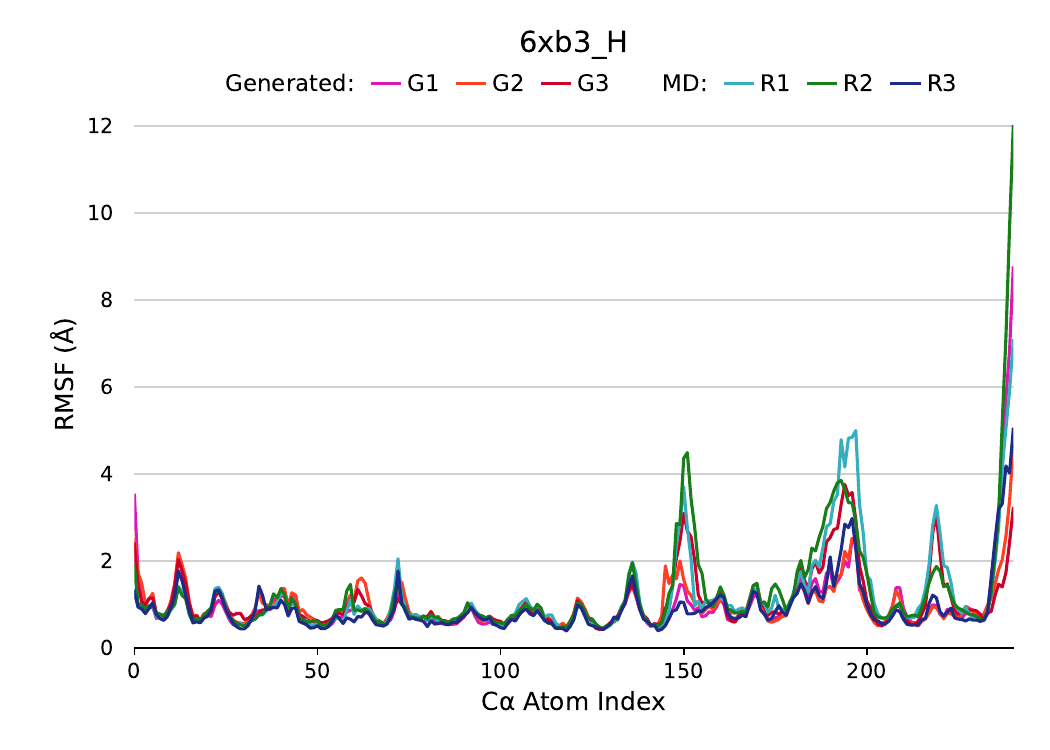}
    \end{minipage}

    \vspace{0.5em}

    \begin{minipage}{0.49\linewidth}
        \centering
        \includegraphics[width=\linewidth]{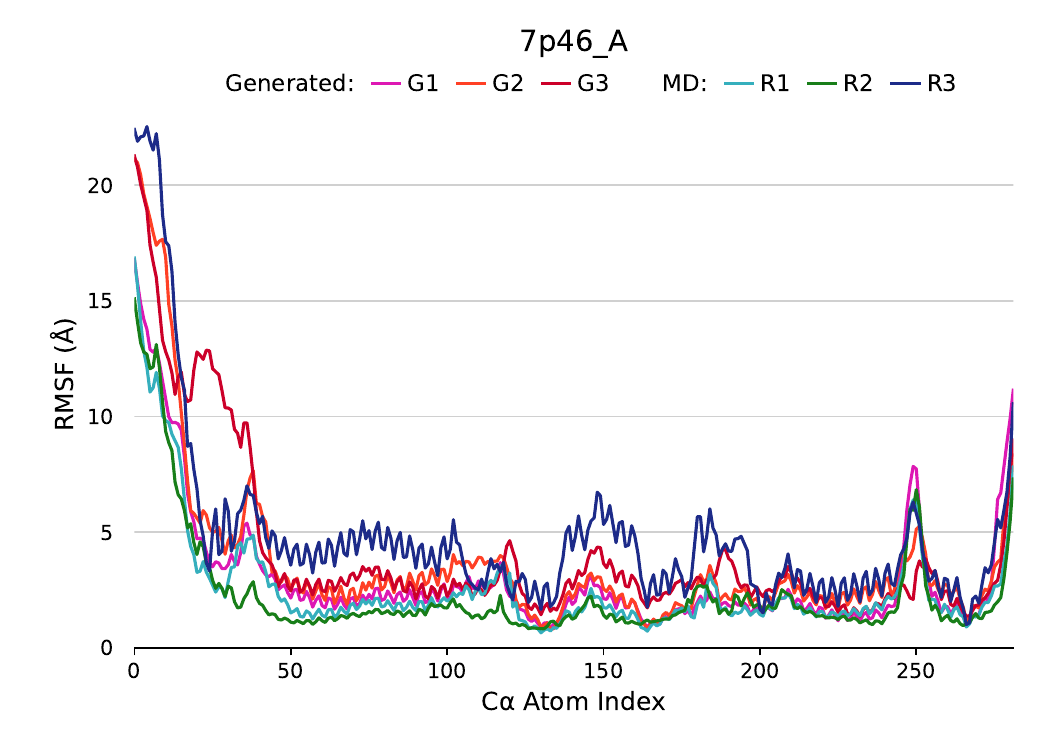}
    \end{minipage}
    \hfill
    \begin{minipage}{0.49\linewidth}
        \centering
        \includegraphics[width=\linewidth]{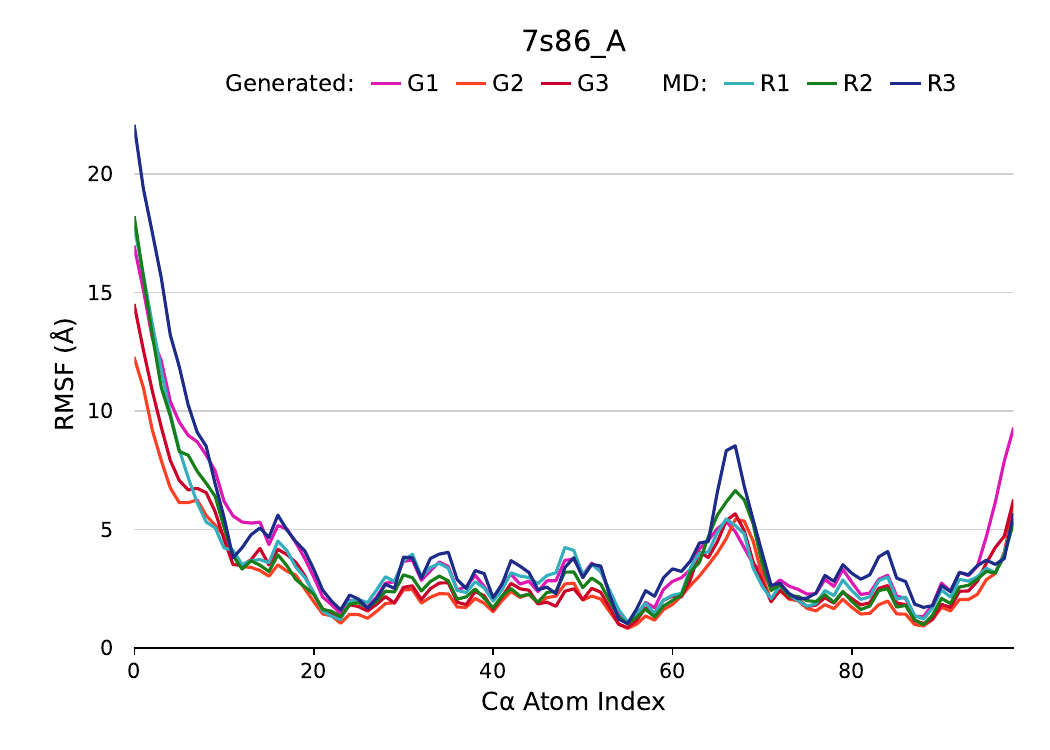}
    \end{minipage}

    \caption{RMSF plots of 6h49\_A, 6l34\_A, 6uof\_A, 6xb3\_H, 7p46\_A, and 7s86\_A.}
    \label{fig:rmsf_plots}
\end{figure}


\end{document}